\documentclass[10pt,twocolumn,letterpaper]{article}

\usepackage[pagenumbers]{cvpr} 

\usepackage{cuted} 

\usepackage{currfile} 

\usepackage{caption} 
\usepackage{microtype}

\renewcommand{\paragraph}[1]{\vspace{.5em}\noindent\textbf{#1.}}

\usepackage{soul}
\setuldepth{foobar}

\usepackage{graphicx}
\usepackage[table]{xcolor}

\usepackage{siunitx}

\usepackage{tabularx}
\usepackage{makecell}

\usepackage{booktabs}
\usepackage{xcolor}

\newcommand{\good}[1]{\textcolor{green!50!black}{\textbf{#1}}}
\newcommand{\bad}[1]{\textcolor{red!70!black}{\textbf{#1}}}

\usepackage{amsthm}

\usepackage[dotinlabels]{titletoc}
\usepackage{etoolbox}

\makeatletter
\patchcmd{\ttl@savel@section}
  {\setlength\@tempdima{1.5em}}
  {\setlength\@tempdima{1.5em}}
  {}{}
\makeatother
\makeatletter
\patchcmd{\ttl@savel@subsection}
  {\@dottedtocline{2}{1.5em}{2.3em}}
  {\@dottedtocline{2}{1.5em}{2.3em}}
  {}{}
\makeatother
\makeatletter
\patchcmd{\ttl@savel@subsubsection}
  {\@dottedtocline{3}{3.8em}{3.2em}}
  {\@dottedtocline{3}{3.8em}{3.2em}}
  {}{}
\makeatother

\makeatletter

\renewcommand{\cvprsect}[1]{%
  \cvprsection[#1]{%
    \texorpdfstring{\hskip -1em.~}{}#1%
  }%
}

\renewcommand{\cvprsubsect}[1]{%
  \cvprsubsection[#1]{%
    \texorpdfstring{\hskip -1em.~}{}#1%
  }%
}

\renewcommand{\cvprsubsubsect}[1]{%
  \cvprsubsubsection[#1]{%
    \texorpdfstring{\hskip -1em.~}{}#1%
  }%
}

\makeatother

\definecolor{cvprblue}{rgb}{0.21,0.49,0.74}
\definecolor{jed}{rgb}{0.8,0.1,0.1}
\usepackage[pagebackref,breaklinks,colorlinks,allcolors=cvprblue]{hyperref}

\def\confName{CVPR}
\def\confYear{2027}

\title{MonoManiac: A Discriminative Method for Flying-Pixel-Free Monocular Metric Geometry Estimation Without Compromising Surface Smoothness}
\author{
Alexandre Olech$^{*}$ \quad
Santiago Velasco-Forero$^{\dagger}$ \quad
Jean-Emmanuel Deschaud$^{*}$ \\
Mines Paris - PSL\\
{\small $^{*}$Centre for Robotics (CAOR), Mines Paris, PSL University \quad $^{\dagger}$Centre for Statistics and Images (STIM), Mines Paris, PSL University
} \\
{\tt\small alexandre.olech@minesparis.psl.eu}
}

\begin{document}
\maketitle

\begin{strip}
    \centering
    \includegraphics[width=\textwidth]{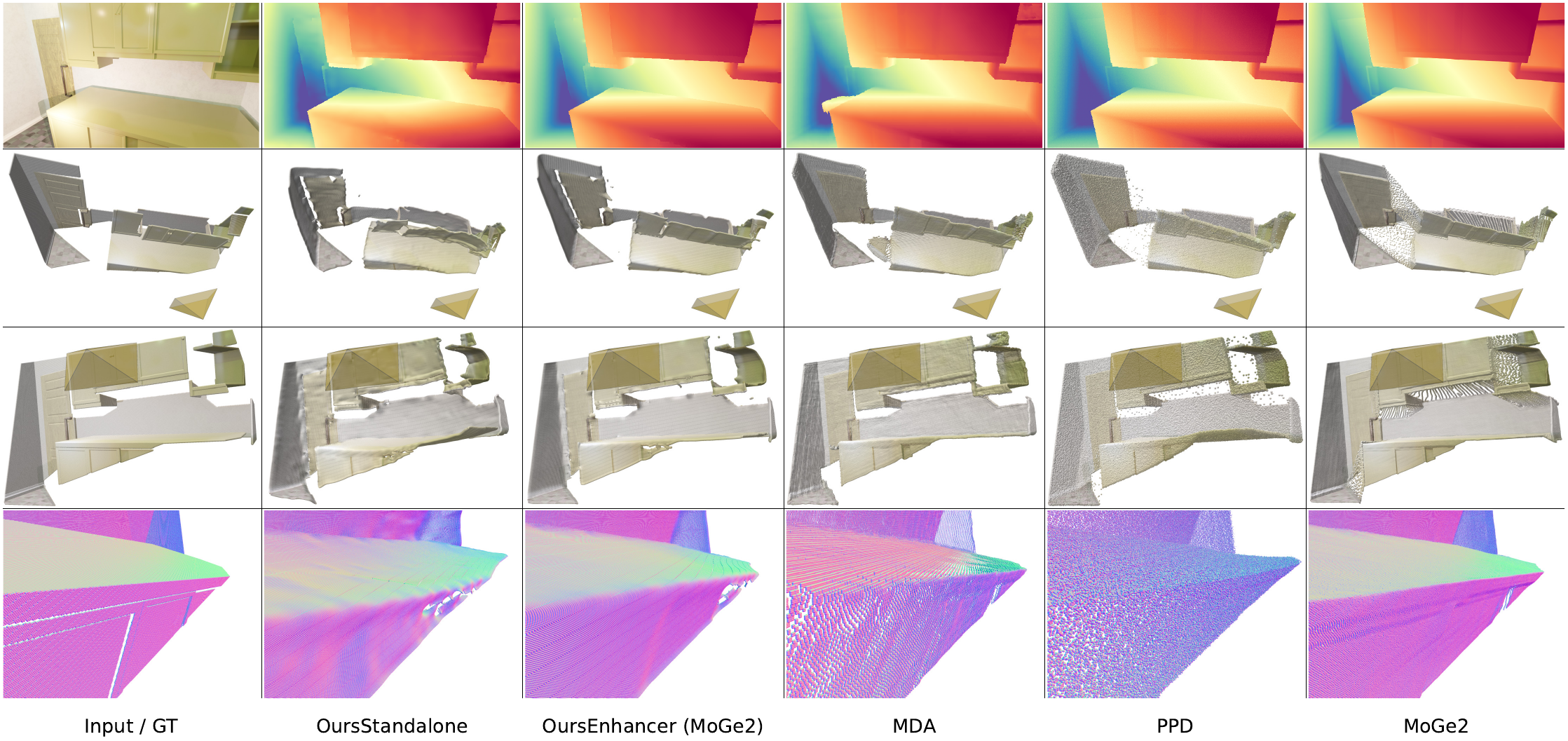}

    \refstepcounter{figure}
    {\small
    \textbf{Figure \thefigure.} First row: input image from WMGStereo-Indoor \cite{wmgstereo} and visualizations of normalized depth predictions for each method. Second and third rows: visualizations of point maps produced by camera rays and optimal metric alignment of each method's predicted depth. Camera rays and position are represented by the yellow frame. Fourth row: same point map from a closer look, with surface normals visualization as detected by the Polyscope library. Check Figure~\ref{fig:depth_and_pcd_views_suppl} for a similar visualization on a more challenging example.
    \label{fig:frontfig}
    }
\end{strip}

\begin{abstract}
Monocular depth estimation aims to recover a scene's 3D geometry from a single image. At occlusion boundaries, interpolating between foreground and background depths creates spurious 3D points known as flying pixels. Although recent works have suggested that only generative approaches could overcome flying-pixel artifacts, we show that a problem reformulation enables flying-pixel-free depth estimation with a discriminative model, preserving the substantial inference-speed advantage of discriminative approaches. We further observe that anti-flying-pixel monocular depth methods tend to compromise surface smoothness. We present MonoManiac, a framework for flying-pixel-free metric depth estimation that preserves surface smoothness. MonoManiac reformulates depth estimation as structural graph prediction through a combination of regression and classification tasks, explicitly predicting geometric boundaries and interpolation relations between points. From the same trained neural network, we derive two inference methods: (1) a standalone depth estimator and (2) a plug-and-play enhancer that provides anti-flying-pixel capabilities to any depth estimator, without fine-tuning, additional training, or method-specific configuration. MonoManiac achieves state-of-the-art performance in standard and boundary-focused depth metrics on zero-shot indoor benchmarks, while directly producing metric predictions, unlike previous anti-flying-pixel approaches. The predicted structural graph also enables 3D mesh extraction without external reconstruction algorithms. We release the code, pretrained model, and data-processing, training, benchmarking, and visualization scripts.
\end{abstract}
\section{Introduction}
\label{sec:intro}

\begin{figure}[t]
    \centering
    \includegraphics[
        width=\linewidth
    ]{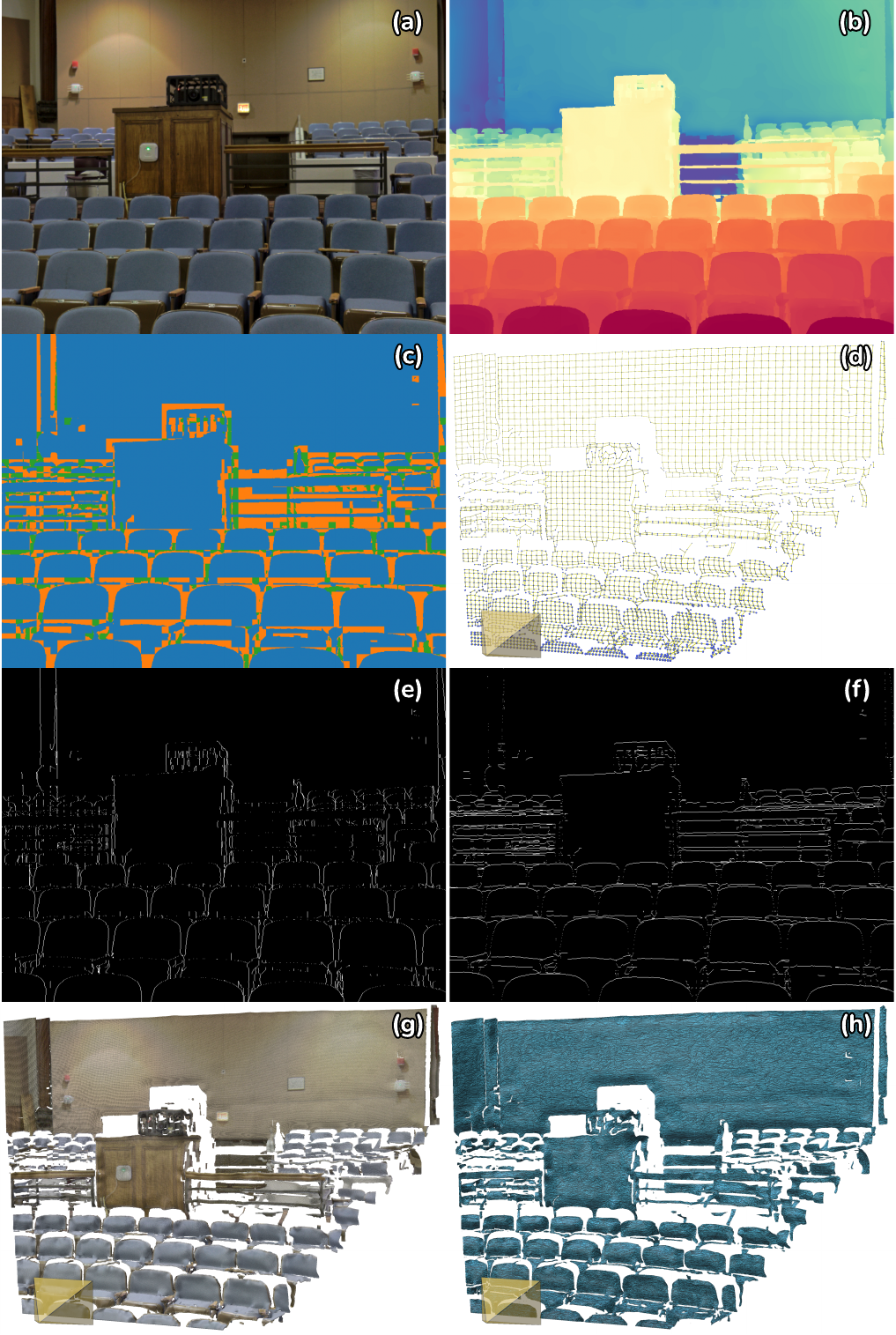}
    \caption{
        Available outputs of OursStandalone, all computed from a single neural network pass, without any external metric alignment needed.
        (a) RGB input from DIODE~\cite{diode}, (b) predicted depth, (c) pixel-level instance assignments, (d) structural graph, (e) horizontal and (f) vertical pixel connectivity, (g) 3D point map, and (h) mesh. These types of outputs are also available in OursEnhancer. See Fig.~\ref{fig:depth_and_pcd_views_suppl} for predictions from other state-of-the-art depth estimators on the same sample.
    }
    \label{fig:ours_predictions_demo}
\end{figure}

\subsection{Anti-Flying-Pixel Monocular Depth Estimation}

\textbf{Monocular Depth Estimation.} Monocular depth estimation aims to recover a depth map from a single image. Recent advances have improved performance on standard depth metrics~\cite{depth_anything_v2, moge_2}, high-resolution depth estimation~\cite{depth_pro}, depth estimation for rare objects~\cite{rad}, 3D geometry~\cite{moge_3}, and generalization across domains. Despite these improvements, a major limitation persists: flying-pixel artifacts.

\noindent
\textbf{Flying Pixels.} Flying pixels are artifacts arising when reconstructing 3D point maps from depth maps. They typically occur where the true depth is discontinuous. Rather than preserving discontinuities, depth estimation methods may predict intermediate depths near boundaries. When back-projected into 3D, these values produce spurious points located between actual surfaces, commonly referred to as \emph{flying pixels}.

\noindent
\textbf{A Systemic Artifact.} Flying pixels are not isolated artifacts in state-of-the-art monocular depth estimation. Rather, they systematically occur near depth discontinuities in most methods, including those leading on standard metrics ($\delta_1$ and AbsRel). This occurs in well-established methods such as~\cite{depth_anything_v2,dav3,moge_2,depth_pro}. These artifacts are widely considered inherent to pixelwise regression and appear to persist despite increased data or compute.

\noindent
\textbf{Consequences for Applications.} In point-cloud-based robotic navigation, flying pixels can falsely indicate obstacles in empty space, causing navigable paths to be classified as blocked. They also degrade surface reconstruction from predicted point maps, as shown in Suppl. Fig.~\ref{fig:mesh_views}, which harms applications that require accurate 3D meshes.

\noindent
\textbf{Anti-Flying-Pixel Monocular Depth Estimation.} In 2025–2026, methods aiming to make correct predictions at occlusion boundaries to avoid flying pixels emerged, such as Pixel-Perfect-Depth (PPD)~\cite{pixel_perfect_depth} and Modeling-Depth-Ambiguity (MDA)~\cite{mda}, both relying on an alternative problem formulation to the traditional regression problem: flow matching~\cite{lipman2023flow} in pixel space for the former, mixture density networks~\cite{bishop1994mixture} for the latter.

\subsection{Limitations of PPD~\cite{pixel_perfect_depth} and MDA~\cite{mda}}

To the best of our knowledge, PPD and MDA are the most effective monocular depth estimators for preventing flying-pixel artifacts. However, they have three limitations affecting performance and practical applicability:

\begin{figure*}[t]
  \centering
   \includegraphics[width=1.0\textwidth]{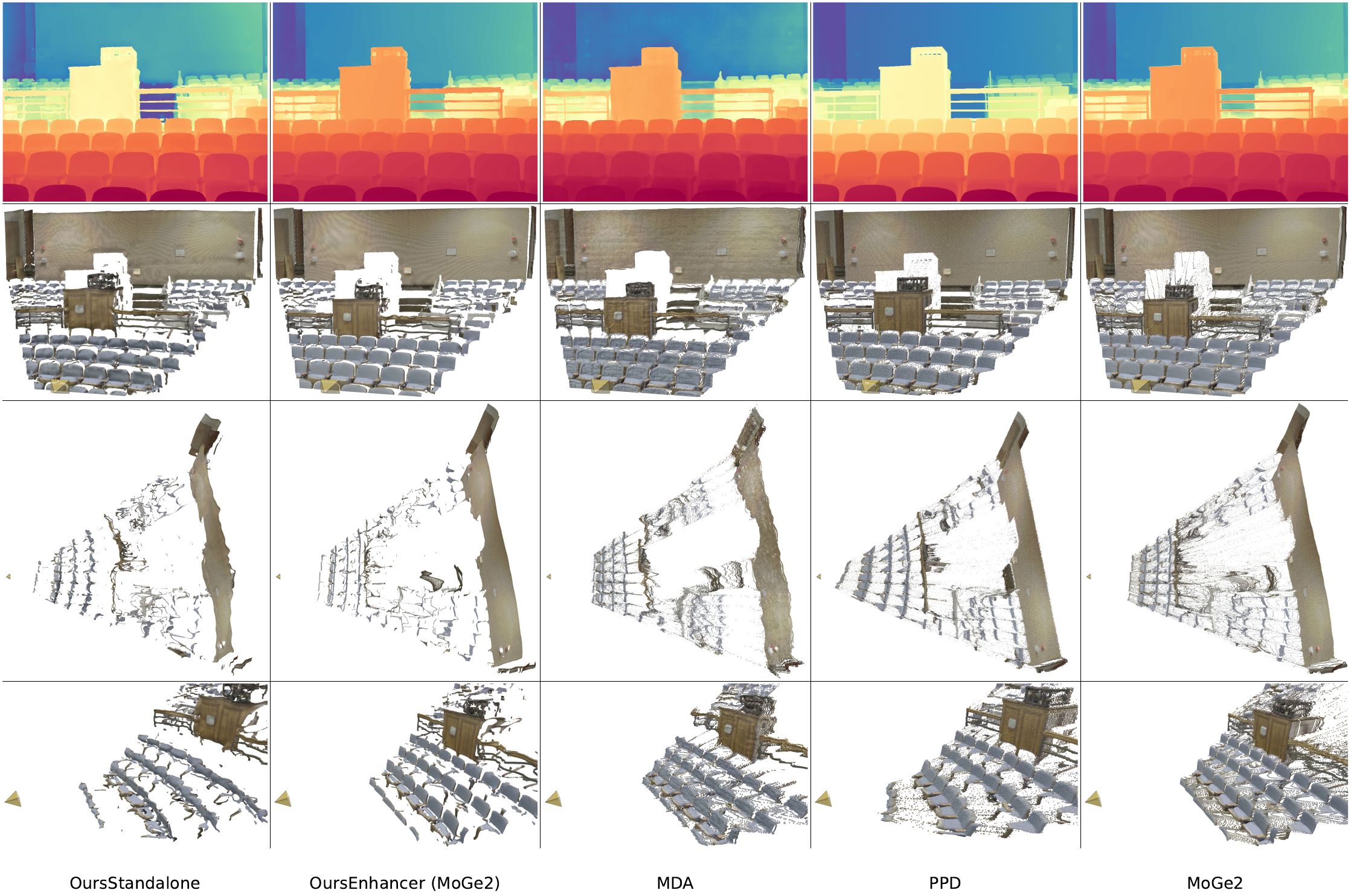}

   \caption{First row: visualizations of normalized depth predictions for each method. The input image from DIODE~\cite{diode} is the same as in Fig.~\ref{fig:ours_predictions_demo}. Rows below: visualizations of point maps produced by camera rays and optimal metric alignment of each method's predicted depth.}
   \label{fig:depth_and_pcd_views_suppl}
\end{figure*}

\label{sec:limits_ppdepth}    
\noindent \textbf{1. Compromising Surface Smoothness.} Compared with pixel-regression methods such as MoGe2~\cite{moge_2}, PPD and MDA produce fewer flying pixels, as can be seen in Fig.~\ref{fig:frontfig}. However, they produce less smooth surfaces than MoGe2 and have incorrect normals on planar surfaces (fourth row). We observe this across all PPD and MDA point clouds: surfaces that should be smooth are systematically irregular. Consequently, depth gradients and Laplacians are very noisy, preventing direct extraction of curvature and boundary information.

\noindent \textbf{2. Non-Metric Methods.} PPD and MDA are relative depth estimators that typically need to align their predictions with those of a metric depth estimator, like MoGe2, in order to make them metric. Metric applications thus require two depth models, increasing inference time and VRAM usage.

\noindent \textbf{3. Remaining Flying Pixels.} Although PPD produces far fewer flying pixels than discriminative methods and VAE-based generative methods such as Marigold~\cite{marigold} and Depth-FM~\cite{depth_fm}, visualizations in \cite{mda} and \cite{moge_3} show that many remain in PPD's point clouds. This is also visible in Fig.~\ref{fig:frontfig} and Fig.~\ref{fig:depth_and_pcd_views_suppl}. MDA largely avoids flying pixels in Fig.~\ref{fig:frontfig}, but produces many in the more challenging example of Fig.~\ref{fig:depth_and_pcd_views_suppl}.

\subsection{General Intuition}

\subsubsection{Three Potential Causes of Flying Pixels}
\label{sec:flying_pixels}

Consistent with the analysis in \cite{pixel_perfect_depth}, we identify three potential causes of flying pixels in discriminative methods using traditional pixel regression (see supplementary material for a definition of this formulation):

\noindent \textbf{C1: Flying Pixels in the Training Data.} Flying pixels in training targets encourage the model to reproduce them.

\noindent \textbf{C2: Architecture Averaging Bias.} Architectures relying on successive downsampling and upsampling operations may introduce averaging effects in their predictions. Notably, interpolation and spatial aggregation can mix neighboring regions, producing intermediate depths near discontinuities. This is common in convolutional architectures.

\noindent \textbf{C3: Regression to the Mean/Median.} As discussed in~\cite{bachlearningtheorybook}, the optimal predictor of a supervised regression problem yields the expected conditional mean under squared-error loss and the conditional median under absolute-error loss. Consequently, when a pixel's depth is ambiguous, the regression objective encourages predictions toward these central values. In particular, if predicting the depth of a pixel located at the boundary between two unconnected objects A and B is ambiguous, with no objective criterion to determine which object the pixel belongs to, the regression formulation will lead to predicting the mean or median depth, producing a flying pixel.

\subsubsection{Our Strategy vs. C1, C2, and C3}

Our approach follows a strategy similar to PPD for addressing C1 and C2: we train on flying-pixel-free datasets and avoid convolutional architectures, relying solely on Vision Transformers and patch-level multilayer perceptrons (MLPs). Our main departure from existing approaches concerns C3. While PPD addresses regression ambiguity through generative modeling, and MDA through mixture density networks, we adopt a fundamentally different strategy: we replace dense pixel-wise depth regression with a collection of geometric classification and conditional regression tasks. The central idea is to predict a structural graph encoding multiple levels of low-ambiguity, patch-level geometric information. This representation transforms the pixel-level prediction problem: rather than directly estimating the exact depth of every pixel through regression, the network first determines its geometric assignment, for example, whether it belongs to instance A or instance B. Depth regression is nevertheless retained, but its role is substantially modified. Instead of performing dense regression over the entire image grid, we estimate depth at a sparse set of selected points where the depth is less ambiguous, as well as connectivity between dense pixels and sparse nodes. We then infer dense depth values by interpolating the depth values of each pixel's connected sparse nodes. Overall, our approach decomposes monocular depth estimation into several complementary tasks designed to reduce local ambiguity while enforcing global geometric consistency at the patch level.
\subsection{Contributions}
We aim to develop a flying-pixel-free metric monocular depth estimation method without compromising surface smoothness. We show that a discriminative model can achieve this by appropriately reformulating the depth prediction problem. On zero-shot indoor benchmarks, MonoManiac achieves state-of-the-art performance on standard and boundary-focused depth metrics. To the best of our knowledge, this work introduces three contributions to monocular geometry estimation:

\noindent \textbf{1. Flying-Pixel-Free Metric Depth Estimation with Improved Surface Fidelity.} We introduce a state-of-the-art method for preventing flying-pixel artifacts that, unlike alternatives, does not compromise surface smoothness. Our method is the first to combine anti-flying-pixel and metric capabilities. Anti-flying-pixel methods often work on simple, synthetic-like scenes, but our approach improves on more challenging, real-world examples. 

\noindent \textbf{2. Versatile Anti-Flying-Pixel Enhancement}. In addition to the standalone version, our network can also be used as an enhancer, providing anti-flying-pixel capability to any depth estimator, without requiring additional training or method-specific configuration. 

\noindent \textbf{3. 3D Mesh Prediction with Efficient Inference}. Our method predicts a surface mesh alongside the point map. The mesh is directly derived from the predicted structural graph, eliminating the need for additional surface reconstruction algorithms and their associated computational overhead.
\section{Related Work}
\label{sec:related_work}

\noindent \textbf{Discriminative Methods.} Compared with multi-view depth estimation, monocular depth estimation is a relatively young research field, with limited capabilities before the 2000s. Between 2009 and 2015, advances in deep learning led to increasingly effective approaches~\cite{make_3D,eigen_2014,eigen_2015}, but with limited generalization beyond training domains. In the early 2020s, zero-shot methods emerged, enabling predictions on unseen datasets, even across domains. MegaDepth~\cite{megadepth} demonstrated zero-shot generalization by leveraging large and diverse data. MiDAS~\cite{midas} showed that using a scale-and-shift-invariant loss enabled successful training on a large, diverse mixture of datasets, improving zero-shot performance. The Depth-Anything family of methods~\cite{depth_anything_v1,depth_anything_v2,dav3} improved performance with larger and more diverse training datasets pseudo-labeled using teacher-student methods. Most recent approaches rely on vision transformers (ViT)~\cite{dosovitskiy2021an} as feature extractors. The DPT~\cite{dpt} decoder improved prediction detail and global coherence over earlier convolutional decoders. However, DPT's convolutional operations can cause spatial averaging and flying pixels (\ref{sec:flying_pixels}). DepthPro~\cite{depth_pro} achieved resolutions up to $1536\times1536$ by combining multi-scale crop predictions through DPT decoders. It also achieved sharper, more accurate boundaries by leveraging gradient and Laplacian-based losses. Another important development was introduced by MoGe~\cite{moge_1}, which directly predicts 3D point maps via an affine-invariant representation, enabling better 3D reconstructions. Metric capabilities were added by MoGe2~\cite{moge_2}. Despite these advances, these methods still systematically produce flying pixels. MoGe3~\cite{moge_3} introduced a self-guided sparse volumetric refiner module within a ViT-based discriminative architecture, which significantly improves the representation of fine geometric details. However, in the limitations section, the authors note that their approach still produces flying pixels. They further state that these flying pixels are inherent to the ``regression-based paradigm'' and ``could be addressed by integrating generative formulations''. One of our core claims is that a discriminative formulation can achieve this.

\noindent \textbf{Generative Methods.} Marigold~\cite{marigold}, GeoWizard~\cite{geowizard} and Depth-FM~\cite{depth_fm} achieved finer-grained results by leveraging generative models, notably by fine-tuning pretrained image-generation models such as Stable Diffusion 2~\cite{stable_diffusion_2} to generate depth maps conditioned on the input image. Pixel-Perfect-Depth (PPD) ~\cite{pixel_perfect_depth} showed that boundary quality could be further improved by removing the variational auto-encoder (VAE) component, substituting latent diffusion by direct pixel-space diffusion. Its architecture combines fine-tuned transformer features with features extracted from frozen, pretrained discriminative depth encoders. Importantly, PPD reports a substantially lower proportion of flying pixels in the resulting point clouds compared with previous approaches. However, as we highlight in \ref{sec:limits_ppdepth}, this approach does not fully solve the flying-pixel problem and introduces new issues.

\begin{figure*}[t]
  \centering
   \includegraphics[width=1.0\textwidth]{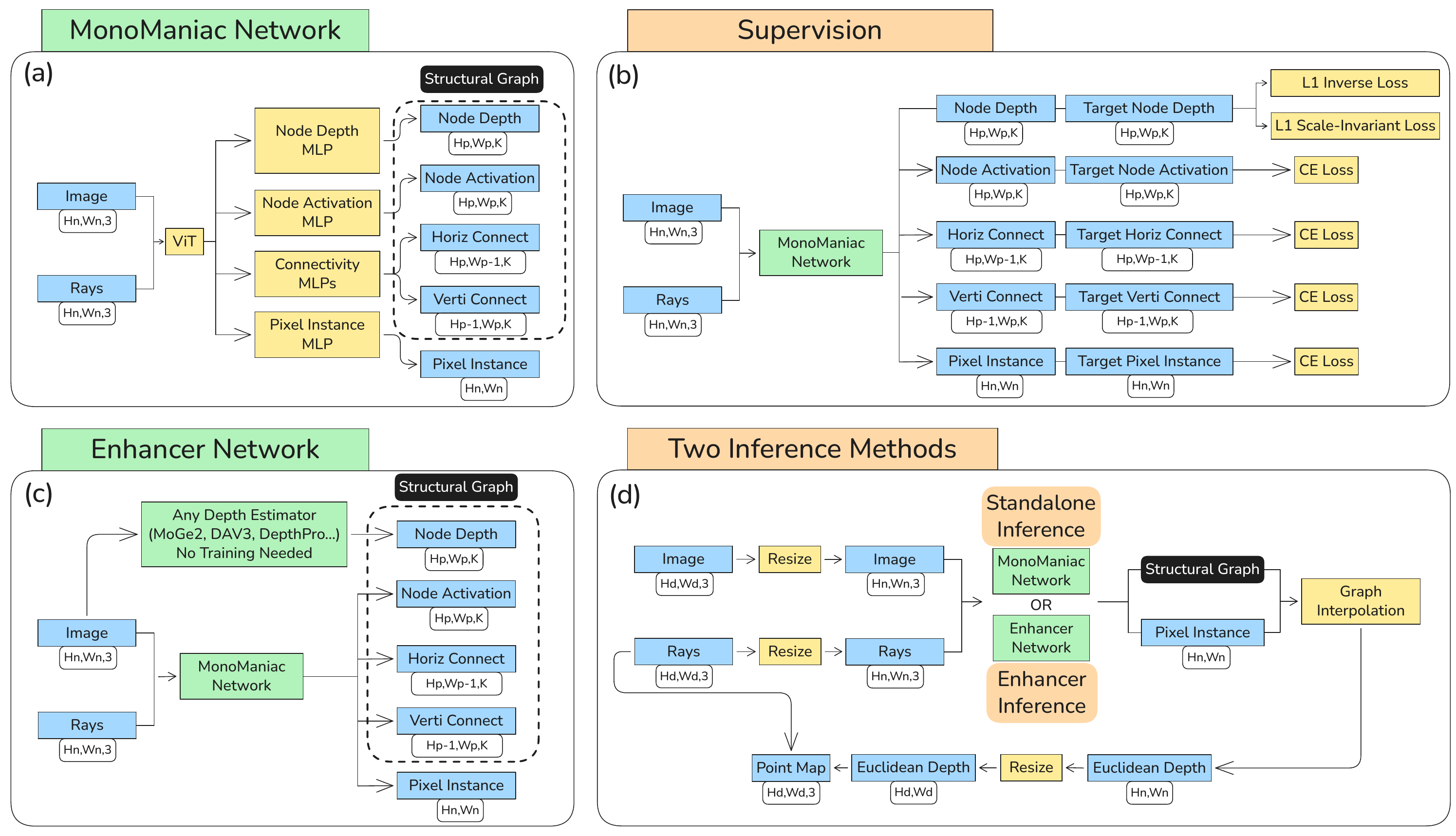}

   \caption{MonoManiac framework. P is the patch size, K the maximum number of nodes per patch. $(H_n,W_n), (H_d,W_d), (H_p,W_p)$ respectively denote network, data and patch grid resolutions. Blue blocks represent tensors, yellow blocks operators, and green blocks neural networks. Note that a single trained MonoManiac network always supports two inference configurations: standalone and enhancer.}
   \label{fig:monomaniac_framework}
\end{figure*}

\noindent \textbf{Discriminative Flying-Pixel-Free Attempts.} The recent work MDA~\cite{mda} observes that the flying-pixel problem is far from solved. Instead of relying on a generative solution, they reformulate the problem so the model can predict, for each pixel, the probability of multiple depth hypotheses. Their approach can be trained with various depth architectures, such as DAV3~\cite{dav3} or VGGT~\cite{vggt}, replacing their single-output predictions with multimodal ones. To our knowledge, MDA is the only existing discriminative method, apart from ours, that claims to avoid flying pixels. Although their analysis of the problem and intuition about what approaches might solve it align with ours, their proposed solution relies on mixture density networks~\cite{bishop1994mixture} that model ambiguity through implicit hypotheses, whereas our methods use explicit geometric hypotheses. For example, the MDA model can predict which pixels have multiple plausible depth hypotheses and stick to one. Our approach, instead, relies on explicitly predicting geometric properties at the patch and pixel level, in order to deduce each pixel's depth, allowing for various explicit geometrical outputs in addition to the depth map and point map, such as 3D mesh, structural graph, connectivity, and pixel instance assignments (Fig.~\ref{fig:ours_predictions_demo}).
\section{Method}
\label{sec:method}

\textbf{Overview.} Given an image and the camera rays associated with it, our network does not predict a dense depth map directly. Instead, it predicts a sparse \emph{structural graph} at the patch level (nodes carry depths, edges encode surface connectivity), together with pixel-to-node assignments. We then recover a dense Euclidean depth map by interpolating a surface over this graph.

\subsection{Inputs and Outputs}

We tackle the problem of estimating metric depth from a single RGB image $I \in \left[0,1\right]^{H_d \times W_d \times 3}$, whose dimensions $(H_d,W_d)$ may vary across samples, with the goal of recovering an accurate 3D point map $P_M \in \mathbb{R}^{H_d \times W_d \times 3}$ in camera coordinates. We assume that the camera model is known and provided as input, and represent it using model-agnostic spherical rays $r \in [-1,1]^{H_d \times W_d \times 3}$, with $\lVert r_{u,v} \rVert_2 = 1$ for every pixel $(u,v)$. Our representation is consistent with Depth-Anything-3~\cite{dav3}, with the simplification that all rays start from the origin. The point map $P_M$ thus decomposes as:

\begin{equation}
    P_M = \frac{P_M}{\lVert P_M \rVert_2} \lVert P_M \rVert_2 = r \odot e  
\end{equation}
where the Euclidean depth  $e \in \mathbb{R}_{+}^{H_d \times W_d \times 1}$ and rays $r$ are defined as $e = \lVert P_M \rVert_2$ and $r = \frac{P_M}{\lVert P_M \rVert_2}$. The operator $\odot$ denotes element-wise multiplication with broadcasting along the channel dimension. We resize $I$ and $r$ to the internal resolution $(H_n,W_n)$ for network inference, predict Euclidean depth at this resolution, and resize it with nearest-neighbor interpolation to obtain $e' \in \mathbb{R}^{H_d \times W_d \times 1}$. The final point map is reconstructed using the original rays as in \cref{eq:final_pmap}. We assume every pixel has an associated 3D point and constrain Euclidean depth to $\left[m,M\right]$.
\begin{equation}
\label{eq:final_pmap}
P_{M}^{'} = r \odot e'
\end{equation}

\subsection{MonoManiac Network}\label{sec:monomaniac_network}
The MonoManiac network is illustrated in panel (a) of Fig.~\ref{fig:monomaniac_framework}. Consider a sample $i$, with the associated $(H_n,W_n,C)$ resized image $I$, the $(H_n,W_n,3)$ resized rays, and, in the case of a training sample from a dataset of size $N$, the $(H_n,W_n,3)$ resized point map $P_{M}$. With a patch size $P=16$, consider the patched $(H_p,W_p,P^{2},3)$ point map, where $(H_p,W_p) = (\frac{H_n}{P},\frac{W_n}{P})$. We define the notion of ``patch geometric instance'' as a set of points inside a patch that are connected together by a continuous surface, in the sense that for any pair of points in the same geometric instance, there is a continuous path through some points inside the patch. Our encoder is a DINOv3~\cite{dinov3} ViT~\cite{dosovitskiy2021an}, modified to accept inputs $(B,6,H_n,W_n)$ of batch size $B$, formed by channel-wise concatenation of images and rays. It produces features $(B,N_p,D)$ where $N_{p} = H_{p} \times W_{p}$ is the number of patches per sample. Spatialized as $(B,D,H_p,W_p)$, these features feed five patch-level MLP heads predicting the structural graph and pixel interpolation relations:

\noindent \textbf{Node Activation Head} ($D \rightarrow K$ logits). It predicts logits $a_{\text{logit}}^{i,j}$ over the possible number of geometric instances per patch $j$. Taking the argmax yields the predicted number of geometric instances $a_{\text{Pred}}^{i,j} \in \{1, ..., K\}$, where $K$ is the maximum number of predictable instances per patch. We use $K=3$ and assume each patch contains at least one geometric instance.

\noindent \textbf{Node Depth Head} ($D \rightarrow K$ Euclidean depth values). It predicts the Euclidean depths $e_{\text{Pred}}^{i,j} \in \left[m,M\right]^{K}$ of the 2D median point of each of the potential $K$ geometric instances in the patch, ordered from nearest to farthest. We bound predictions in $\left[m,M\right]$ using a sigmoid transformation. The resulting points form graph nodes.

\noindent \textbf{Two Connectivity Heads} ($D \rightarrow 2K$ logits for $K$ potential instances and two binary activation values). Separate heads handle horizontal (left/right) and vertical (top/bottom) connectivity. Each prediction indicates whether a geometric instance is directly connected to an instance in the corresponding neighboring patch through a continuous surface.

\noindent \textbf{Pixel Instance Head} ($D \rightarrow P^{2}K$ such that each pixel of the patch has $K$ logits). It predicts which geometric instance within the patch each pixel belongs to (closest, second closest, third, etc.), as shown in panel (c) of Fig.~\ref{fig:ours_predictions_demo}.

\subsection{Supervision}
\label{subsec:supervision}

Supervision is illustrated in panel (b) of Fig.~\ref{fig:monomaniac_framework}. Each head has a dedicated loss.

\noindent \textbf{Node Activation Loss.} These labels are learned with the classification loss $\mathcal{L}_{\text{act}}$ (\cref{eq:loss_act}), where $l_{\text{CE}}$ is a standard cross-entropy term.

\noindent \textbf{Node Depth Loss.} These values are learned with the regression loss $\mathcal{L}_{\text{reg}}$ (\cref{eq:loss_reg}). Although this branch aims to learn the Euclidean depth of specific points, knowledge from the field of monocular depth estimation on dense pixels can be used to better supervise this part. Following DepthPro~\cite{depth_pro}, we supervise over inverse depth (\cref{eq:loss_inv,eq:loss_inv_small}) as well as scale-invariant depth (\cref{eq:loss_scaled,eq:loss_scaled_small}). In \cref{eq:loss_scaled_small}, $s_{i} \in \mathbb{R}$ is the optimal scaling for sample $i$ to align the predicted node depths with their targets in $\ell_2$ distance. Unlike DepthPro, which applies metric and scale/shift-invariant losses to different datasets, we found that combining both on every sample improved training. We use scale invariance alone, as shift invariance provided no benefit. We supervise only active patch nodes, as defined by $a_{\text{True}}^{i,j}$, ignoring inactive nodes' predictions.

\noindent \textbf{Connectivity Loss.} We supervise connectivity with cross-entropy over active instances only.

\noindent\textbf{Pixel Instance Loss.} These labels are learned through classification via a cross-entropy loss.

\noindent \textbf{Training Loss.} Our training loss is described in \cref{eq:training_loss}, where $\mathcal{L}_\text{inst},\mathcal{L}_\text{hz},\mathcal{L}_\text{vt}$ denote the pixel instance, horizontal connectivity and vertical connectivity losses.
    {\small
        \begin{align}
            &\mathcal{L}(\theta) = \mathcal{L}_\text{reg}(\theta) + \mathcal{L}_\text{act}(\theta) + \mathcal{L}_\text{inst}(\theta) + \mathcal{L}_\text{hz}(\theta) + \mathcal{L}_\text{vt}(\theta) \label{eq:training_loss} \\
            &\mathcal{L}_{\text{act}}\left(\theta\right) = \frac{1}{N}\sum_{i=1}^{N}\frac{1}{N_p}\sum_{j=1}^{N_p} l_{\text{CE}}\left(a_{\text{logit}}^{i,j}\left(\theta\right), a_{\text{True}}^{i,j}\right) \label{eq:loss_act} \\
            &\mathcal{L}_{\text{reg}}\left(\theta\right) = \mathcal{L}_{\text{inv}}\left(\theta\right) + \mathcal{L}_{\text{scaled}}\left(\theta\right) \label{eq:loss_reg}\\
            &\mathcal{L}_{\text{inv}}\left(\theta\right) = \frac{1}{N}\sum_{i=1}^{N} \frac{1}{N_p}\sum_{j=1}^{N_p}l_{\text{inv}}\left(e_{\text{Pred}}^{i,j}\left(\theta\right), e_{\text{True}}^{i,j}, a_{\text{True}}^{i,j}\right) \label{eq:loss_inv}\\
            &\mathcal{L}_{\text{scaled}}\left(\theta\right) = \frac{1}{N}\sum_{i=1}^{N} \frac{1}{N_p}\sum_{j=1}^{N_p}l_{\text{scaled}}\left(e_{\text{Pred}}^{i,j}\left(\theta\right), e_{\text{True}}^{i,j}, a_{\text{True}}^{i,j}\right) \label{eq:loss_scaled}\\
            &l_{\text{inv}}\left(e_{\text{Pred}}^{i,j}, e_{\text{True}}^{i,j}, a_{\text{True}}^{i,j}\right) = \frac{1}{a_{\text{True}}^{i,j}}\sum_{c=1}^{a_{\text{True}}^{i,j}} \left|\frac{1}{e_{\text{Pred}}^{i,j,c}} - \frac{1}{e_{\text{True}}^{i,j,c}}\right| \label{eq:loss_inv_small} \\            
            &l_{\text{scaled}}\left(e_{\text{Pred}}^{i,j}, e_{\text{True}}^{i,j}, a_{\text{True}}^{i,j}\right) = \frac{1}{a_{\text{True}}^{i,j}}\sum_{c=1}^{a_{\text{True}}^{i,j}} \left|s_{i}\times e_{\text{Pred}}^{i,j,c} - e_{\text{True}}^{i,j,c}\right| \label{eq:loss_scaled_small}
        \end{align}        
    }

\subsection{Inference}

\noindent \textbf{Structural Graph.} During inference only, a structural graph is derived from predictions. Panel (d) of Fig.~\ref{fig:ours_predictions_demo} shows a 3D visualization of the resulting graph. We detail its construction here. The predicted node activations determine which nodes are active in each patch: we activate one node per active geometric instance. For nodes with connections predicted as active, we connect the node to the neighboring patch node with the closest predicted depth. We mask pixel assignments to inactive instances with $-\infty$ logits, restricting assignments to predicted active instances. We deduce each instance's 2D median from pixel assignments. We recover its 3D node by multiplying the corresponding camera ray by its predicted depth. To ensure consistency with pixel-level instance assignments, we remove predicted connections between instances lacking adjacent pixels. The resulting 3D active nodes and their connections fully define the structural graph.

\noindent \textbf{Two Inference Methods.} Our two inference methods are illustrated in panel (d) of Fig.~\ref{fig:monomaniac_framework}. They differ only in how node depths are estimated.
\begin{itemize}
\item In the \textbf{standalone method}, node depths come from the dedicated MLP head described in Sec.~\ref{sec:monomaniac_network}.

\item In the \textbf{enhancer method}, they are estimated using any other depth estimation method by querying the 2D node coordinates predicted by MonoManiac on the dense depth map predicted by the external method. The resulting enhancer network is illustrated in panel (c) of Fig.~\ref{fig:monomaniac_framework}.
\end{itemize}
\noindent \textbf{Graph Interpolation.} During inference only, we recover dense pixel depths by fitting points to an interpolation surface that connects the node of the geometric instance of the pixel with the immediate vertical (top and bottom) and horizontal (left and right) connected nodes. For isolated nodes, all assigned pixels inherit the node depth. We obtain a $(H_n,W_n)$ depth map at the internal resolution, which we resize to the original data resolution $(H_d,W_d)$ using nearest-neighbor interpolation.
    
\begin{table}
  \centering
  \footnotesize
\definecolor{rankone}{RGB}{255,239,166}
\definecolor{ranktwo}{RGB}{226,226,226}
\definecolor{rankthree}{RGB}{238,211,178}
\setlength{\tabcolsep}{2pt}
\resizebox{\linewidth}{!}{%
\begin{tabular}{lccccccccc}
\toprule
 & \multicolumn{9}{c}{WMGStereo-Indoor} \\
\cmidrule(lr){2-10}
 & \multicolumn{3}{c}{Boundaries} & \multicolumn{2}{c}{Metric} & \multicolumn{2}{c}{Scaled} & \multicolumn{2}{c}{Scaled + Shifted} \\
\cmidrule(lr){2-4}
\cmidrule(lr){5-6}
\cmidrule(lr){7-8}
\cmidrule(lr){9-10}
Method & CD $\downarrow$ & T2P $\downarrow$ & P2T $\downarrow$ & AbsRel $\downarrow$ & $\delta_1 \uparrow$ & AbsRel $\downarrow$ & $\delta_1 \uparrow$ & AbsRel $\downarrow$ & $\delta_1 \uparrow$ \\
\midrule
\multicolumn{10}{l}{\textit{Methods with observed anti-flying-pixel capacity}} \\
OursEnhancer (MoGe2) & \cellcolor{rankone}0.203 & \cellcolor{rankone}0.232 & \cellcolor{ranktwo}0.175 & \cellcolor{rankone}16.68 & \cellcolor{rankone}75.82 & \cellcolor{ranktwo}7.64 & \cellcolor{rankthree}90.56 & \cellcolor{ranktwo}6.89 & \cellcolor{rankthree}92.64 \\
OursStandalone & \cellcolor{rankthree}0.227 & \cellcolor{ranktwo}0.266 & \cellcolor{rankthree}0.189 & \cellcolor{ranktwo}24.37 & \cellcolor{ranktwo}57.17 & \cellcolor{rankthree}8.88 & \cellcolor{ranktwo}92.52 & \cellcolor{rankthree}7.82 & \cellcolor{rankone}94.73 \\
MDA~\cite{mda} & \cellcolor{ranktwo}0.206 & \cellcolor{rankthree}0.281 & \cellcolor{rankone}0.132 & \cellcolor{rankthree}57.70 & 0.70 & \cellcolor{rankone}6.02 & \cellcolor{rankone}92.77 & \cellcolor{rankone}5.83 & \cellcolor{ranktwo}94.30 \\
PPD~\cite{pixel_perfect_depth} & 0.275 & 0.310 & 0.239 & 77.49 & \cellcolor{rankthree}1.52 & 22.03 & 71.62 & 10.90 & 87.91 \\
\midrule
\multicolumn{10}{l}{\textit{Methods with systematic flying-pixel artifacts}} \\
DepthPro~\cite{depth_pro} & 0.204 & 0.206 & 0.202 & 18.12 & 65.49 & 6.64 & 92.65 & 5.85 & 94.64 \\
MoGe2~\cite{moge_2} & 0.226 & 0.220 & 0.232 & 16.63 & 75.87 & 7.54 & 90.67 & 6.74 & 92.73 \\
DAV2~\cite{depth_anything_v2} & 0.301 & 0.371 & 0.230 & 101.70 & 0.01 & 127.04 & 38.24 & 8.88 & 89.33 \\
DAV3~\cite{dav3} & 0.214 & 0.261 & 0.167 & 60.81 & 0.47 & 6.67 & 92.06 & 6.22 & 93.79 \\
\bottomrule
\end{tabular}%
}

  \caption{Boundary and standard metrics evaluated on WMGStereo-Indoor~\cite{wmgstereo}, a synthetic dataset with high-quality boundaries. Among methods with anti-flying-pixel capacity, the top-3 results are highlighted as \colorbox[RGB]{255,239,166}{first}, \colorbox[RGB]{226,226,226}{second}, and \colorbox[RGB]{238,211,178}{third}.}
  \label{tab:quanti_boundary}
\end{table}

\subsection{Training Details}\label{sec:training_details}
We train and evaluate our method on indoor datasets. The training dataset consists of $25K$ samples collected from the Hypersim~\cite{hypersim} dataset, with erroneous scenes removed upon visualization of rays, depth maps, and images. We process each sample to generate the geometric training labels: node activations, depths, connectivity, and pixel instances. Horizontal flipping of all tensors doubles the dataset to 50K samples. We optimize with AdamW~\cite{adamw} and a cosine annealing scheduler to minimize the loss in \cref{eq:training_loss}. We initialize the ViT with DINOv3~\cite{dinov3} ViT-H+ pretrained weights and make all modules learnable. We trained for 9 epochs, as the different loss terms began to exhibit signs of overfitting at slightly different points around this epoch. Training took 10 h 32 min on a single H100 GPU. We provide further details on data curation, data processing, and training in the supplementary material.

\begin{table*}
  \centering
  \footnotesize
\definecolor{rankone}{RGB}{255,239,166}
\definecolor{ranktwo}{RGB}{226,226,226}
\definecolor{rankthree}{RGB}{238,211,178}
\setlength{\tabcolsep}{2pt}
\resizebox{\linewidth}{!}{%
\begin{tabular}{lcccccccccccccccccc}
\toprule
 & \multicolumn{6}{c}{NYU-Depth-V2} & \multicolumn{6}{c}{DIODE-Indoor} & \multicolumn{6}{c}{iBims-1} \\
\cmidrule(lr){2-7}
\cmidrule(lr){8-13}
\cmidrule(lr){14-19}
 & \multicolumn{2}{c}{Metric} & \multicolumn{2}{c}{Scaled} & \multicolumn{2}{c}{Scaled + Shifted} & \multicolumn{2}{c}{Metric} & \multicolumn{2}{c}{Scaled} & \multicolumn{2}{c}{Scaled + Shifted} & \multicolumn{2}{c}{Metric} & \multicolumn{2}{c}{Scaled} & \multicolumn{2}{c}{Scaled + Shifted} \\
\cmidrule(lr){2-3}
\cmidrule(lr){4-5}
\cmidrule(lr){6-7}
\cmidrule(lr){8-9}
\cmidrule(lr){10-11}
\cmidrule(lr){12-13}
\cmidrule(lr){14-15}
\cmidrule(lr){16-17}
\cmidrule(lr){18-19}
Method & AbsRel $\downarrow$ & $\delta_1 \uparrow$ & AbsRel $\downarrow$ & $\delta_1 \uparrow$ & AbsRel $\downarrow$ & $\delta_1 \uparrow$ & AbsRel $\downarrow$ & $\delta_1 \uparrow$ & AbsRel $\downarrow$ & $\delta_1 \uparrow$ & AbsRel $\downarrow$ & $\delta_1 \uparrow$ & AbsRel $\downarrow$ & $\delta_1 \uparrow$ & AbsRel $\downarrow$ & $\delta_1 \uparrow$ & AbsRel $\downarrow$ & $\delta_1 \uparrow$ \\
\midrule
\multicolumn{19}{l}{\textit{Methods with observed anti-flying-pixel capacity}} \\
OursEnhancer (MoGe2) & \cellcolor{rankone}7.09 & \cellcolor{rankone}96.31 & \cellcolor{rankone}4.14 & \cellcolor{rankone}97.51 & \cellcolor{rankone}3.73 & \cellcolor{rankone}97.67 & \cellcolor{ranktwo}23.52 & \cellcolor{ranktwo}43.33 & \cellcolor{rankone}8.22 & \cellcolor{rankone}91.39 & \cellcolor{rankone}6.02 & \cellcolor{rankone}93.94 & \cellcolor{ranktwo}14.75 & \cellcolor{ranktwo}73.76 & \cellcolor{rankone}4.15 & \cellcolor{rankone}98.19 & \cellcolor{rankone}3.01 & \cellcolor{rankone}98.56 \\
OursStandalone & \cellcolor{ranktwo}13.15 & \cellcolor{ranktwo}86.09 & \cellcolor{rankthree}6.48 & \cellcolor{ranktwo}96.28 & \cellcolor{rankthree}5.35 & \cellcolor{ranktwo}96.96 & \cellcolor{rankone}22.24 & \cellcolor{rankone}53.85 & \cellcolor{rankthree}10.65 & \cellcolor{rankthree}87.92 & \cellcolor{rankthree}7.72 & \cellcolor{rankthree}92.18 & \cellcolor{rankone}12.65 & \cellcolor{rankone}86.15 & \cellcolor{rankthree}5.55 & \cellcolor{ranktwo}96.86 & \cellcolor{rankthree}4.30 & \cellcolor{ranktwo}98.23 \\
MDA~\cite{mda} & \cellcolor{rankthree}60.27 & 1.17 & \cellcolor{ranktwo}5.06 & \cellcolor{rankthree}96.16 & \cellcolor{ranktwo}4.63 & \cellcolor{rankthree}96.47 & \cellcolor{rankthree}61.16 & \cellcolor{rankthree}3.90 & \cellcolor{ranktwo}8.37 & \cellcolor{ranktwo}90.48 & \cellcolor{ranktwo}6.23 & \cellcolor{ranktwo}93.63 & \cellcolor{rankthree}63.34 & \cellcolor{rankthree}2.07 & \cellcolor{ranktwo}5.02 & \cellcolor{rankthree}96.71 & \cellcolor{ranktwo}3.52 & \cellcolor{rankthree}97.56 \\
PPD~\cite{pixel_perfect_depth} & 81.28 & \cellcolor{rankthree}1.59 & 24.17 & 65.75 & 5.76 & 95.67 & 82.28 & 2.20 & 29.43 & 56.65 & 8.25 & 91.05 & 82.45 & 1.50 & 24.36 & 65.97 & 5.75 & 95.67 \\
\midrule
\multicolumn{19}{l}{\textit{Methods with systematic flying-pixel artifacts}} \\
DepthPro~\cite{depth_pro} & 9.24 & 93.22 & 5.18 & 96.97 & 4.47 & 97.38 & 29.08 & 25.72 & 8.92 & 90.59 & 6.76 & 93.87 & 11.86 & 88.76 & 4.84 & 97.12 & 3.69 & 97.94 \\
MoGe2~\cite{moge_2} & 7.06 & 96.37 & 4.10 & 97.57 & 3.67 & 97.73 & 23.51 & 43.35 & 8.21 & 91.41 & 6.01 & 93.95 & 14.71 & 73.60 & 4.01 & 98.37 & 2.84 & 98.73 \\
DAV2~\cite{depth_anything_v2} & 101.23 & 0.00 & 107.59 & 45.35 & 4.37 & 97.85 & 104.58 & 0.00 & 92.29 & 47.66 & 6.40 & 95.46 & 101.48 & 0.00 & 87.72 & 49.55 & 4.00 & 98.09 \\
DAV3~\cite{dav3} & 58.15 & 1.66 & 5.73 & 95.83 & 5.00 & 96.67 & 62.39 & 2.90 & 11.17 & 86.92 & 7.90 & 91.43 & 64.43 & 1.96 & 5.19 & 96.03 & 4.31 & 97.16 \\
\bottomrule
\end{tabular}%
}

  \caption{Classical depth metrics evaluated on three real-world indoor datasets: NYU-Depth-V2~\cite{nyu_depth_v2}, DIODE-Indoor~\cite{diode}, and iBims-1~\cite{ibims_1}. Among methods with anti-flying-pixel capacity, the top-3 results are highlighted as \colorbox[RGB]{255,239,166}{first}, \colorbox[RGB]{226,226,226}{second}, and \colorbox[RGB]{238,211,178}{third}.}
  \label{tab:quanti_classical}
\end{table*}
\section{Experiments}
\label{sec:experiments}

We evaluate all methods at each dataset's original resolution to avoid bias toward methods specialized for a specific benchmark resolution. For all methods, we resize the final prediction using nearest-neighbor interpolation, which gives the best results in terms of avoiding flying pixels and boundary quality. For all OursEnhancer results presented here, MoGe2~\cite{moge_2} is the enhanced method. 

\subsection{Qualitative Results}

\noindent \textbf{Anti-Flying-Pixel Capability.} By ``anti-flying-pixel capability'', we denote the ability for a method to not systematically produce flying pixels at each depth discontinuity. Fig.~\ref{fig:frontfig} shows that MoGe2 lacks this capability. Systematic flying pixels also appear for DAV3~\cite{dav3} in the first figure of MDA~\cite{mda}, and for DAV2~\cite{depth_anything_v2} and DepthPro~\cite{depth_pro} in the first figure of PPD~\cite{pixel_perfect_depth}. Fig.~\ref{fig:frontfig}, Fig.~\ref{fig:depth_and_pcd_views_suppl}, and visualizations in~\cite{mda} show that PPD still produces visible but more isolated flying pixels than MoGe2, preserving empty space in some regions. In Fig.~\ref{fig:frontfig}, most boundary regions are free of flying pixels for OursStandalone, OursEnhancer, and MDA. In the more complex scene of Fig.~\ref{fig:depth_and_pcd_views_suppl}, MDA and PPD produce systematic flying pixels around the first four rows of seats, unlike our standalone and enhancer methods.

\noindent \textbf{Surface Smoothness.} In the fourth row of Fig.~\ref{fig:frontfig}, PPD reconstructs a noisy, irregular surface with incorrect normals. MDA produces a less noisy but still irregular surface, resembling small vertical planes with incorrect normals where the surface should be horizontal. Our enhancer and standalone methods produce smoother surfaces with accurate normal colors on horizontal and vertical planes, approaching MoGe2's surface quality. Overall, only our enhancer and standalone methods avoid flying pixels without compromising surface smoothness.

\subsection{Quantitative Results}

Tables~\ref{tab:quanti_boundary} and~\ref{tab:quanti_classical} report zero-shot results on four datasets: NYU-Depth-V2~\cite{nyu_depth_v2}, DIODE-Indoor~\cite{diode}, iBims-1~\cite{ibims_1}, and WMGStereo-Indoor~\cite{wmgstereo}. We report AbsRel and $\delta_1$ under three settings. Each setting compares a different prediction tensor against $z_{\text{gt}}$. The ``Metric'' setting evaluates raw depth predictions without external metric alignment. The ``Scaled'' setting evaluates predictions optimally scaled to minimize $\ell_2$ distance. The ``Scaled + Shifted'' setting optimally aligns predictions in scale and shift by minimizing $\ell_2$ distance (calculations detailed in the supplementary).

\noindent \textbf{Relative Depth.} We assess relative depth performance using the ``Scaled + Shifted'' columns. OursStandalone outperforms DAV3 on $\delta_1$ across all four datasets. It also outperforms MDA and PPD on iBims-1, NYU-Depth-V2, and WMGStereo-Indoor. On AbsRel, OursStandalone is behind MDA but outperforms PPD across all datasets and DAV3 on DIODE-Indoor. OursEnhancer largely preserves MoGe2's performance, with only minor drops in $\delta_1$ and $\text{AbsRel}$. We attribute these differences to geometry changes near depth boundaries, where $\delta_1$ and $\text{AbsRel}$ are unreliable metrics that tend to favor methods that produce flying pixels; consequently, these differences should not be interpreted as evidence of degraded geometric quality (further discussion in the supplementary). Among methods with anti-flying-pixel capabilities, OursEnhancer outperforms PPD and MDA on both metrics for NYU-Depth-V2, DIODE-Indoor, and iBims-1. On WMGStereo-Indoor, it outperforms PPD on both metrics. Both variants achieve state-of-the-art zero-shot relative depth performance on indoor datasets: OursEnhancer leads among anti-flying-pixel methods, while our standalone model remains competitive and outperforms PPD.

\noindent \textbf{Metric Capabilities.} OursStandalone achieves competitive metric performance, outperforming MoGe2 on both metrics for iBims-1 and DIODE-Indoor. OursEnhancer retains MoGe2's advantage over DepthPro on both metrics for WMGStereo-Indoor and NYU-Depth-V2. In contrast, earlier anti-flying-pixel methods such as MDA and PPD are non-metric and do not claim metric capability. Thus, our two variants are the only known methods combining metric and anti-flying-pixel capabilities.

\noindent \textbf{Boundary Quality.} To assess reconstruction near depth discontinuities, we optimally align each predicted depth map and back-project it along camera rays into 3D. Following PPD and MDA, we measure boundary accuracy using $\ell_2$ Chamfer distance (CD) between predicted and ground-truth point subsets near Canny-detected edges~\cite{canny}. We refer to these subsets as \emph{Canny points}. We evaluate this metric only on WMGStereo-Indoor, a synthetic dataset with accurately defined depth boundaries. We exclude real-world datasets because their acquisition processes do not sufficiently preserve boundary geometry for reliable evaluation. We also report the two directional components of CD: ground-truth-to-prediction (T2P) and prediction-to-ground-truth (P2T). T2P measures the distance from each ground-truth Canny point to its nearest predicted Canny point, reflecting how well the prediction covers the ground-truth boundaries. Conversely, P2T measures the distance from each predicted Canny point to its nearest ground-truth Canny point, reflecting how closely predicted boundaries adhere to the ground truth. Consequently, T2P better indicates missing or poorly reconstructed boundary regions, whereas P2T is more sensitive to spurious geometry and flying pixels near depth discontinuities. OursEnhancer ranks first on CD, ahead of DepthPro and MDA, substantially improving over MoGe2 alone. It also substantially outperforms MDA and PPD on T2P, indicating better boundary reconstruction. On P2T, OursEnhancer is behind MDA but substantially outperforms PPD. OursStandalone outperforms PPD and DAV2 on CD. It also outperforms PPD, DepthPro, MoGe2, and DAV2 on P2T, which is consistent with its observed anti-flying-pixel capabilities.

\noindent \textbf{Inference Time and Memory.} (Measurement details in Suppl. Table~\ref{tab:quanti_inf_cost}.) Our methods are substantially faster than PPD, reflecting the inference-speed advantage of discriminative over generative approaches. In addition, OursStandalone uses less VRAM than both MDA and PPD, benefiting from being metric and therefore not requiring alignment with a second loaded depth model.
\section{Conclusion}
We have presented MonoManiac, a framework for flying-pixel-free metric depth estimation. Both our Standalone and Enhancer variants achieve state-of-the-art performance on quantitative depth benchmarks. Qualitative results demonstrate their superior ability to avoid flying pixels while preserving surface smoothness, a combination not achieved by existing methods. Standalone provides an all-in-one solution with low VRAM requirements, while Enhancer can enhance any depth estimation model to avoid flying pixels while largely preserving its original predictions. Furthermore, by directly predicting a structural graph, MonoManiac enables 3D mesh extraction without additional reconstruction algorithms, opening up new possibilities for 3D applications.
\section{LLM Usage Statement}

Only one generative AI tool was used in this work: ChatGPT Plus in ``Chat'' mode. No agentic AI coding tools, such as Codex or Claude Code, were used. The specific uses are detailed below.

\noindent No LLMs were used for related work research, ideation, or conducting experiments.

\noindent \textbf{Writing assistance:}
\begin{itemize}
    \item Refining the wording of selected author-written sentences without altering their meaning or the structure of the text. Revisions were performed one sentence at a time, with every suggested change reviewed by the authors before being applied.
    \item Identifying typographical and grammatical errors, with all suggested corrections individually reviewed by the authors before being applied.
\end{itemize}

\noindent \textbf{Code assistance:}
\begin{itemize}
    \item Suggesting debugging approaches during project development. The vast majority of the code was written manually by the authors, and no AI-generated code was incorporated without prior review.
    \item Generating scripts to create tables from JSON files, with all generated code reviewed by the authors. All experimental scripts used to run benchmarks and produce these JSON files were written entirely by the authors.
    \item Generating scripts to assemble existing PNG images into PDF figures, with all generated code reviewed by the authors. All experimental scripts used to generate these PNG images were written entirely by the authors.
\end{itemize}

%

\clearpage
\maketitlesupplementary

\section*{Table of Contents}
\startcontents
\printcontents{ }{1}{}
\clearpage

\section{Code}
The code for MonoManiac is publicly available at \url{https://github.com/Ol3x/monomaniac}. The repository contains the data-processing, training, benchmarking, and visualization scripts used in our experiments, together with instructions for reproducing the results reported in the paper.

\section{Limitations and Potential Improvements}
\label{sec:limitations_improvements}

We discuss limitations of the current method and potential directions for further improvement. 

\noindent \textbf{1. Remaining Flying Pixels on Vegetation.} We still observe flying pixels around trees, where the complex pattern of depth discontinuities can be poorly captured by our patch-based representation, as shown in \cref{fig:diode_outdoor_moge2_enhancer}. Vegetation is also challenging for all other methods evaluated in our benchmark, which likewise exhibit flying-pixel artifacts in such regions. For MonoManiac specifically, this limitation could be partly due to the fixed level of geometric complexity imposed by our representation within each patch. Our current implementation uses a maximum of $K=3$ geometric instances per patch, providing a practical balance between geometric expressiveness and computational efficiency. Highly complex regions, such as those containing trees with many fine depth discontinuities, could benefit from additional instances. While increasing $K$ or the image resolution provides straightforward ways to increase representational capacity, a more efficient direction would be to adapt the number of potential geometric instances to local scene complexity, rather than using a fixed-size prediction for every patch.

\noindent \textbf{2. Preserving Sharp Normal Transitions.} As shown in \cref{fig:frontfig} of the main paper, our standalone and enhancer methods produce smooth surfaces with more accurate normals than PPD~\cite{pixel_perfect_depth} and MDA~\cite{mda}, while preserving sharp depth discontinuities. In some cases, such as the boundary between the green and purple planes, the transition between surfaces with different orientations is smoother than in MoGe2~\cite{moge_2}'s prediction and the ground truth. This behavior follows from our formulation, which explicitly models depth discontinuities while interpolating within continuous regions. A promising extension would be to incorporate depth-gradient discontinuities into the definition of geometric instances, enabling sharper transitions between differently oriented surfaces while retaining surface smoothness. 

\section{Discussion}

\subsection{Post-hoc Flying-Pixel Removal vs. Accurate Boundary Estimation}
\label{sec:removal_vs_accurate_boundary_estimation}

In Sec.~\ref{sec:intro} from the main paper, we define Anti-Flying-Pixel Monocular Depth Estimation as the problem of producing accurate depth predictions at occlusion boundaries so as to avoid flying pixels. We distinguish this objective from post-hoc flying-pixel suppression in reconstructed point clouds. Although both can be useful for point-cloud applications requiring reduced flying-pixel artifacts, they address fundamentally different research problems: estimating the depth at a pixel versus removing the corresponding 3D point. Removing a point does not determine what the depth at that pixel should be and therefore does not constitute depth estimation.

\noindent Formally, given an input image $I$ and an externally defined validity mask $M$, the estimator is expected to predict a depth value for every valid pixel:
\begin{equation}
    f(I)_p \in \mathbb{R}_{>0},
    \qquad \forall p \text{ such that } M_p = 1.
\end{equation}
For evaluation against ground-truth depth $z_{\text{gt}}$, the set of evaluated pixels is determined exclusively by the ground-truth validity mask:
\begin{equation}
    \mathcal{V}
    =
    \left\{
        p \;\middle|\; M^{\text{gt}}_p = 1
    \right\},
    \qquad
    \mathcal{L}
    =
    \frac{1}{|\mathcal{V}|}
    \sum_{p\in\mathcal{V}}
    \ell\!\left(f(I)_p, z_{\text{gt},p}\right),
\end{equation}
where $\ell$ denotes the evaluation error measure. Thus, every pixel marked as valid by the ground truth contributes to the evaluation, independently of whether the estimator would prefer to suppress or invalidate that prediction. The validity mask is therefore imposed externally by the input or evaluation protocol and is not chosen by the estimator. A method cannot avoid making a depth prediction at a difficult pixel by declaring that pixel invalid. A method that instead predicts its own validity mask and suppresses selected points addresses a point-suppression problem rather than the depth-estimation problem defined here.

\subsection{Importance of Metric Capability for Applications}

\begin{figure*}[t]
    \centering
    \includegraphics[width=\textwidth]{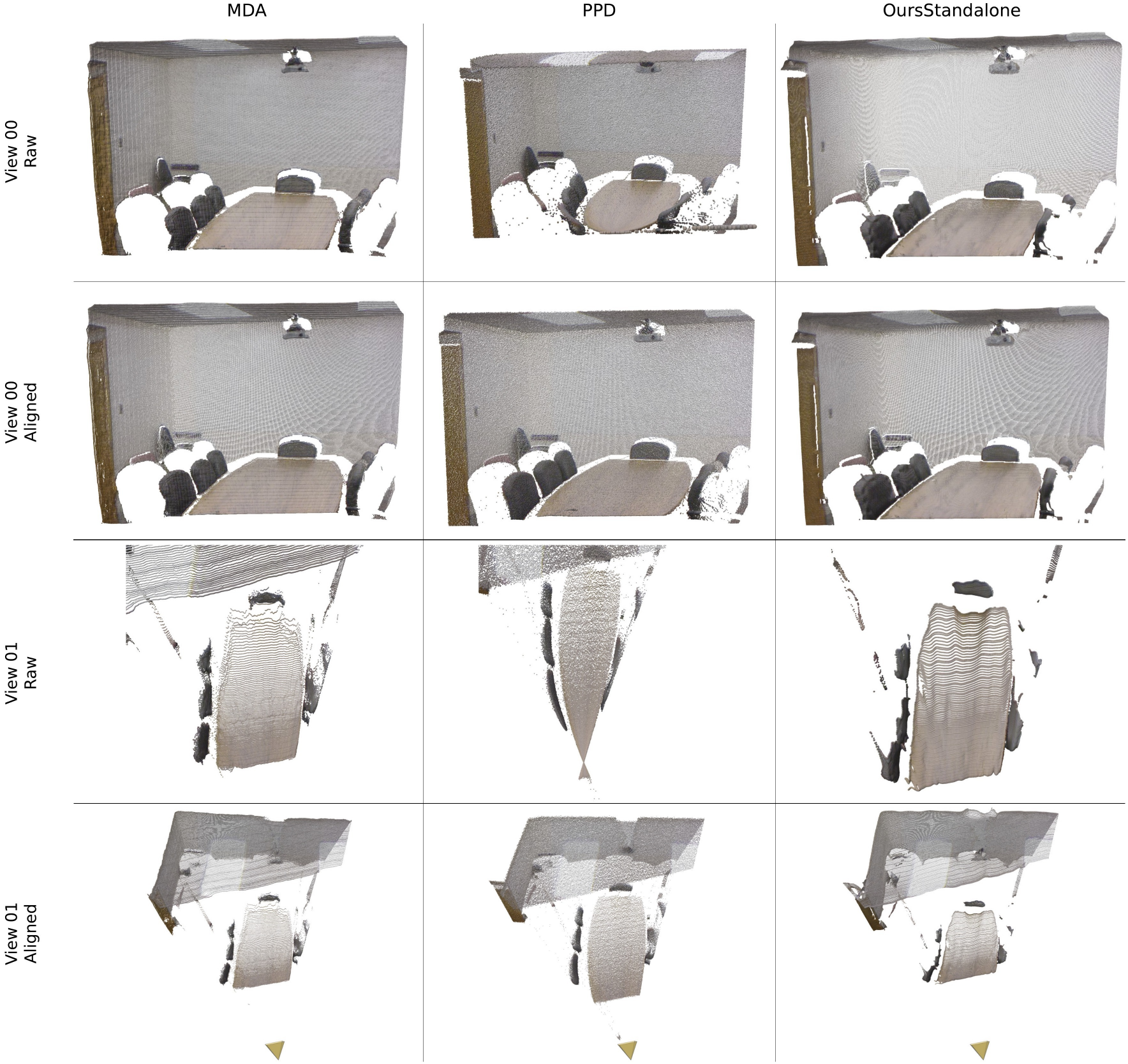}
    \caption{\textbf{Point-cloud reconstruction with and without metric alignment.} We compare two views of point clouds reconstructed from the predictions of MDA, PPD, and OursStandalone on an image from NYU-Depth-V2~\cite{nyu_depth_v2}. ``Raw'' denotes direct projection of the predicted $z$-depth along the planar camera rays without metric alignment, whereas ``Aligned'' denotes projection after optimal scale-and-shift alignment to the ground-truth $z$-depth. Within a scale-and-shift ambiguity, the scale component alone induces only a global scaling of the reconstructed point cloud, whereas the shift component generally distorts its geometry. Accordingly, the unaligned PPD prediction exhibits clear geometric distortion, while the unaligned MDA prediction remains largely undistorted, consistent with its strong performance under scale-only alignment. OursStandalone, being metric, also reconstructs an undistorted point cloud directly from its unaligned prediction without an external alignment mechanism.}
    \label{fig:raw_vs_aligned_point_clouds}
\end{figure*}

Relative-depth methods are attractive because removing the requirement to recover absolute physical scale simplifies the learning problem and facilitates training across heterogeneous datasets with incompatible depth scales or conventions, as emphasized for example by MiDaS~\cite{midas}. However, this invariance comes at the cost of metric information. In particular, the other anti-flying-pixel methods that we are aware of and consider in our benchmark, MDA and PPD, are non-metric. As discussed in Sec.~\ref{sec:intro} in the main paper, using such methods in metric 3D applications requires an additional alignment or metric-depth module. For a non-metric $z$-depth prediction defined up to a global scale and shift, the scale ambiguity alone does not distort the reconstructed geometry, since it simply induces a global scaling of the point cloud. In contrast, an additive shift in $z$-depth produces different 3D displacements along different camera rays and therefore generally distorts the reconstructed geometry. Consequently, directly projecting a scale-and-shift-ambiguous $z$-depth prediction along the camera rays does not guarantee a point cloud that is geometrically correct even up to a global similarity transform. We illustrate this effect in \cref{fig:raw_vs_aligned_point_clouds}, where we compare point clouds reconstructed directly from the raw predicted $z$-depth with those obtained after optimal scale-and-shift alignment of $z$-depth. The distortion is particularly apparent for PPD without alignment. Although directly projecting the raw PPD prediction onto rays is not the reconstruction procedure implemented in the authors' released code, where MoGe2 can be used for metric alignment, this comparison illustrates a more general limitation of scale-and-shift-ambiguous depth prediction: such methods cannot be used to reconstruct undistorted 3D geometry without first resolving the shift ambiguity through an external alignment mechanism. This therefore limits the applicability of scale-and-shift-ambiguous depth methods not only in metric point-cloud applications, but in point-cloud reconstruction more generally. Interestingly, the AbsRel and $\delta_1$ results of MDA in the ``Scaled'' setting of \cref{tab:quanti_boundary,tab:quanti_classical} in the main paper show that it already performs well when only a global scale is corrected, whereas PPD benefits substantially more from scale-and-shift alignment. Consistently, \cref{fig:raw_vs_aligned_point_clouds} shows that the unaligned predictions of both MDA and OursStandalone yield largely undistorted geometry when projected along the camera rays, whereas the unaligned PPD $z$-depth prediction produces clear geometric distortion. This illustrates that undistorted point clouds can be reconstructed without external alignment in two cases: when the method is effectively accurate up to a global scale, as observed for MDA, or when the method is already metric, as for OursStandalone.

\subsection{Depth Estimation With or Without Knowledge of Camera Rays and Consequences for Applications}

Our method assumes that the camera rays are known and provides them explicitly as input. In contrast, some methods do not assume known camera rays, but instead estimate the camera geometry or directly predict a point map without constraining the predicted 3D points to lie on the true rays. Such methods may appear to have broader applicability because they can also operate when the camera calibration is unknown. However, this does not necessarily make them more broadly applicable in practice. In many robotics and calibrated-camera settings, the camera rays are known and it is desirable to enforce that each predicted 3D point lies on the ray corresponding to its image pixel. Methods that predict unconstrained 3D points do not in general guarantee this consistency with the known camera geometry. In MonoManiac, by contrast, the reconstructed points are hard-constrained to lie on the provided camera rays. This makes the prediction intrinsically consistent with the calibrated camera model and directly suited to applications in which such geometric consistency is required.

\subsection{A General Formulation of the Traditional Monocular Depth Estimation Discriminative Problem}
\label{sec:tradi_problem}
As introduced in Sec.~\ref{sec:intro} in the main paper, we use the term \emph{traditional pixel regression formulation} to refer to the standard discriminative formulation of monocular depth estimation described below.
For a predictor $f_\theta$ of parameters $\theta$, the basic regression objective of monocular depth estimation can be characterized by the following loss term:

\begin{equation}
  \mathcal{L}\left(\theta\right) = \frac{1}{|\mathcal{M}|} \sum_{i \in \mathcal{M}} l\left(y_i, f_{\theta}\left(x_{i}\right)\right)
  \label{eq:standard_pixel_regression}
\end{equation}
where $\mathcal{M}$ is the mask of valid pixels, $y_i$ represents the depth of pixel $i$, and $x_i$ is the input to the predictor, which is usually a single image $x_i \in \left[0,1\right]^{H \times W \times 3}$ of height $H$ and width $W$, or a tuple consisting of the image and additional camera information, which we express as unit-sphere camera rays $r \in \mathbb{R}^{H \times W \times 3}$ satisfying $\lVert r_{u,v} \rVert_2 = 1$ for every pixel $(u,v)$. The loss $l$ is typically the absolute error, $l : \mathbb{R} \times \mathbb{R} \rightarrow \mathbb{R}^{+}$, with $l(y_i,z_i) = |y_i-z_i|$. We use \emph{traditional pixel regression formulation} to refer to any weighted combination of the standard pixel regression loss \eqref{eq:standard_pixel_regression}, its scale-and-shift-adjusted variants, and auxiliary losses or regularization terms.

\subsection{How Standard Depth Metrics May Favor Flying-Pixel-Prone Approaches}

As discussed in Sec.~\ref{sec:experiments} in the main paper, the small changes in AbsRel and $\delta_1$ observed when applying our anti-flying-pixel enhancer should not be interpreted directly as evidence of degraded boundary quality. The enhancer primarily modifies predictions around depth discontinuities, whereas standard pixelwise depth metrics do not explicitly measure whether the predicted geometry at such discontinuities lies on one of the physical surfaces or instead lies spuriously between them. In some cases, these metrics can even favor flying-pixel-prone predictions. We distinguish two situations below.

\noindent \textbf{Evaluation Ground Truth Containing Flying Pixels.} NYU-Depth-V2~\cite{nyu_depth_v2}, DIODE~\cite{diode}, and iBims-1~\cite{ibims_1} contain flying-pixel artifacts in their evaluation depth maps. In this setting, a method can improve standard pixelwise depth metrics by reproducing an acquisition artifact present in the ground truth. Conversely, an anti-flying-pixel method that predicts a physically more plausible surface depth at the same pixel can receive a larger error simply because its prediction does not reproduce the artifact. Standard metrics computed against such ground truth therefore cannot be interpreted as measuring the correctness of boundary geometry.

\noindent \textbf{Flying-Pixel-Free Evaluation Ground Truth.} The same issue can arise even when the evaluation depth itself is flying-pixel-free, as in WMGStereo~\cite{wmgstereo}. Consider two neighboring pixels on opposite sides of an occlusion boundary, with ground-truth $z$-depths of $3$\,m and $4$\,m. Suppose an anti-flying-pixel method predicts $(3,3)$\,m: one pixel is assigned exactly to the correct surface, while the other is assigned to the wrong surface. Now consider a flying-pixel-prone method that predicts $(3.5,3.5)$\,m, placing both pixels at an intermediate depth that corresponds to neither physical surface. For the anti-flying-pixel prediction, the two-pixel AbsRel is
\begin{equation}
    \frac{1}{2}
    \left(
        \frac{|3-3|}{3}
        +
        \frac{|3-4|}{4}
    \right)
    =
    0.125,
\end{equation}
while $\delta_1=0.5$, since only the first pixel satisfies the $\delta_1$ criterion. For the flying-pixel-prone prediction,
\begin{equation}
    \frac{1}{2}
    \left(
        \frac{|3.5-3|}{3}
        +
        \frac{|3.5-4|}{4}
    \right)
    \approx
    0.146,
\end{equation}
yet $\delta_1=1.0$, because both intermediate predictions remain within the multiplicative $1.25$ threshold of their respective ground-truth depths. This example illustrates the mismatch particularly clearly. If, for instance, an application considers an absolute depth error larger than $30$\,cm to be a failure, the anti-flying-pixel method produces one exact hit and one miss, whereas the flying-pixel-prone method produces two misses, each lying $50$\,cm away from the corresponding physical surface. Nevertheless, $\delta_1$ assigns the flying-pixel-prone prediction a perfect score over these two pixels, while assigning only $0.5$ to the anti-flying-pixel prediction; AbsRel is also relatively similar between the two cases. Thus, standard depth metrics can reward intermediate predictions at occlusion boundaries even when those predictions correspond to flying pixels rather than to either physical surface. These examples motivate evaluating anti-flying-pixel behavior with metrics that explicitly account for 3D boundary geometry, rather than relying exclusively on conventional pixelwise depth metrics such as AbsRel and $\delta_1$.

\subsection{Hard vs. Soft Constraints for Depth Estimation}

Monocular depth estimation can be viewed as the problem of approximating a dense depth function
\begin{equation}
    e :
    \{1,\ldots,H\}
    \times
    \{1,\ldots,W\}
    \rightarrow
    \mathbb{R}_{+},
\end{equation}
or equivalently a $z$-depth function, depending on the adopted convention. Beyond minimizing the prediction error itself, one generally seeks depth functions with desirable geometric properties, such as accurate occlusion boundaries, smooth surfaces, and the absence of flying pixels. From this perspective, incorporating geometric priors amounts to restricting the space of admissible depth functions toward solutions satisfying these properties.

A common approach is to retain a direct dense-regression formulation while encouraging the desired geometry through additional loss terms or regularizers. For example, DepthPro~\cite{depth_pro} supplements depth supervision with losses involving depth gradients and the Laplacian. Such terms impose \emph{soft constraints}: violations remain possible, but are penalized by the training objective. The extent to which these geometric properties are ultimately respected therefore depends on the optimization process, the relative weighting of the losses, and the capacity of the model to satisfy several objectives simultaneously.

MonoManiac instead moves part of the geometric prior from the loss function into the output representation itself. Rather than directly predicting an unconstrained dense depth map, the network predicts a structural graph through node depths, node activations, connectivity, and pixel-instance assignments. The final dense Euclidean-depth prediction is then deterministically reconstructed from these quantities through graph interpolation. Consequently, the predicted depth map is restricted to the family of depth functions representable by this structural formulation.

This distinction can be expressed abstractly by considering a conventional predictor
\begin{equation}
    f_{\theta} : \mathcal{X} \rightarrow \mathcal{E},
\end{equation}
where $\mathcal{E}$ denotes the space of dense depth maps. In MonoManiac, the network instead predicts a graph representation
\begin{equation}
    g_{\theta} : \mathcal{X} \rightarrow \mathcal{G},
\end{equation}
followed by a deterministic reconstruction operator $\Phi$,
\begin{equation}
    e = \Phi\!\left(g_{\theta}(x)\right).
\end{equation}
The resulting prediction therefore belongs to the restricted set
\begin{equation}
    \mathcal{E}_{\mathrm{graph}}
    =
    \left\{
        \Phi(G)
        \mid
        G \in \mathcal{G}
    \right\}
    \subseteq
    \mathcal{E}.
\end{equation}

The structural rules imposed by $\Phi$ therefore act as \emph{hard constraints} on the form of the final prediction: once a graph has been predicted, the reconstructed depth map cannot violate the structural relations encoded by that graph. This does not imply that the predicted graph itself is necessarily correct; errors in node activation, connectivity, or pixel-instance assignment can still lead to incorrect geometry. Rather, it means that the admissible output space is constrained by construction, instead of relying exclusively on penalties that encourage the desired behavior.

This formulation also allows MonoManiac to rely primarily on comparatively simple regression and classification objectives, based mostly on $\ell_1$ and cross-entropy losses, without requiring careful weighting between complex loss terms or elaborate loss-scheduling procedures (such as activating a gradient loss only after a predefined number of training epochs) while encoding part of the desired geometric behavior directly in the prediction representation and reconstruction procedure.

\section{Additional Quantitative Results}
\subsection{Inference Cost}
\label{sec:inference_cost}

Table~\ref{tab:quanti_inf_cost} reports memory usage and inference time for metric point-map prediction using anti-flying-pixel methods. Unlike in Tables \ref{tab:quanti_boundary} and \ref{tab:quanti_classical} from the main paper, this evaluation does not use ground-truth depth for metric alignment. To better reflect a typical inference scenario, we align non-metric predictions using an external metric model and include its memory and runtime costs. We use MoGe2~\cite{moge_2} as an external alignment module, which, as reported in the table, offers relatively low memory consumption and fast inference compared with other state-of-the-art methods, such as DepthPro~\cite{depth_pro}. Our standalone method uses substantially less VRAM than PPD+MoGe2 and MDA+MoGe2, and runs faster than PPD+MoGe2 but slower than MDA+MoGe2. Our enhancer requires more VRAM than PPD but less than MDA, and runs faster than PPD but slower than MDA.

\begin{table*}[t]
  \centering
  \footnotesize
\definecolor{rankone}{RGB}{255,239,166}
\definecolor{ranktwo}{RGB}{226,226,226}
\definecolor{rankthree}{RGB}{238,211,178}
\setlength{\tabcolsep}{3pt}
\resizebox{\linewidth}{!}{%
\begin{tabular}{lccccccc}
\toprule
  & \multicolumn{1}{c}{Relative depth} & \multicolumn{1}{c}{Metric alignment} & \multicolumn{4}{c}{Total Inference Time} & \multicolumn{1}{c}{Memory} \\
\cmidrule(lr){2-2}
\cmidrule(lr){3-3}
\cmidrule(lr){4-7}
\cmidrule(lr){8-8}
Method & Median (ms) & Median (ms) & Mean (ms) $\downarrow$ & Median (ms) $\downarrow$ & Std (ms) & FPS $\uparrow$ & Peak VRAM (GB) $\downarrow$ \\
\midrule
\multicolumn{8}{l}{\textit{Methods with observed anti-flying-pixel capacity}} \\
OursStandalone & - & - & \cellcolor{ranktwo}184.7 & \cellcolor{ranktwo}180.0 & 11.0 & \cellcolor{ranktwo}5.55 & \cellcolor{rankone}3.70 \\
OursEnhancer (MoGe2) & - & - & \cellcolor{rankthree}218.5 & \cellcolor{rankthree}215.7 & 6.3 & \cellcolor{rankthree}4.64 & \cellcolor{rankthree}5.67 \\
MDA~\cite{mda} + MoGe2~\cite{moge_2} align. & 84.4 & 38.8 & \cellcolor{rankone}123.5 & \cellcolor{rankone}123.4 & 15.5 & \cellcolor{rankone}8.10 & 7.40 \\
PPD~\cite{pixel_perfect_depth} + MoGe2~\cite{moge_2} align. & 426.9 & 42.5 & 470.2 & 469.3 & 4.5 & 2.13 & \cellcolor{ranktwo}5.36 \\
\midrule
\multicolumn{8}{l}{\textit{Methods with systematic flying-pixel artifacts}} \\
DepthPro~\cite{depth_pro} & - & - & 379.7 & 379.1 & 5.1 & 2.64 & 8.00 \\
MoGe2~\cite{moge_2} & - & - & 39.3 & 39.3 & 0.6 & 25.46 & 2.28 \\
\bottomrule
\end{tabular}%
}

  \caption{Inference cost of metric 3D point-map prediction from an RGB image and camera rays, evaluated on 400 samples from NYU-Depth-V2~\cite{nyu_depth_v2}, DIODE-Indoor~\cite{diode}, iBims-1~\cite{ibims_1}, and WMGStereo-Indoor~\cite{wmgstereo}, using 100 randomly selected samples from each dataset. All methods use a batch size of 1. For methods requiring metric alignment, we report relative-depth inference, alignment, and total costs separately. Among methods with anti-flying-pixel capacity, the top-3 results are highlighted as \colorbox[RGB]{255,239,166}{first}, \colorbox[RGB]{226,226,226}{second}, and \colorbox[RGB]{238,211,178}{third}.}
  \label{tab:quanti_inf_cost}
\end{table*}

\subsection{Additional Enhancer Results}

To further evaluate the generality of the enhancer formulation, we report results for OursEnhancer using three different base depth regressors: MoGe2, DepthPro, and DAV3. In \cref{tab:enhancer_boundary_results}, each enhancer variant is compared directly against its corresponding base regressor. Across all three variants, adding MonoManiac leads to lower P2T boundary error. This consistent improvement is particularly relevant to the anti-flying-pixel capability of the enhancer, since P2T measures the distance from predicted boundary points to the corresponding ground-truth boundary geometry. Conversely, we observe higher T2P for the enhancer variants than for their corresponding base regressors, indicating reduced coverage of the ground-truth boundary geometry. The results therefore reveal a tradeoff in which the enhancer improves the geometric accuracy of predicted boundary points while not necessarily improving boundary coverage. For CD, OursEnhancer (MoGe2) achieves the best result among the six evaluated configurations.

\begin{table*}[t]
    \centering
    \footnotesize
\setlength{\tabcolsep}{4pt}
\resizebox{\linewidth}{!}{%
\begin{tabular}{lccccccccc}
\toprule
 & \multicolumn{9}{c}{WMGStereo-Indoor} \\
\cmidrule(lr){2-10}
 & \multicolumn{3}{c}{Boundaries} & \multicolumn{2}{c}{Metric} & \multicolumn{2}{c}{Scaled} & \multicolumn{2}{c}{Scaled + Shifted} \\
\cmidrule(lr){2-4}
\cmidrule(lr){5-6}
\cmidrule(lr){7-8}
\cmidrule(lr){9-10}
Method & CD $\downarrow$ & T2P $\downarrow$ & P2T $\downarrow$ & AbsRel $\downarrow$ & $\delta_1 \uparrow$ & AbsRel $\downarrow$ & $\delta_1 \uparrow$ & AbsRel $\downarrow$ & $\delta_1 \uparrow$ \\
\midrule
MoGe2 & 0.226 & 0.220 & 0.232 & 16.63 & 75.87 & 7.54 & 90.67 & 6.74 & 92.73 \\
OursEnhancer (MoGe2) & 0.203 & 0.232 & 0.175 & 16.68 & 75.82 & 7.64 & 90.56 & 6.89 & 92.64 \\
\addlinespace
DepthPro & 0.204 & 0.206 & 0.202 & 18.12 & 65.49 & 6.64 & 92.65 & 5.85 & 94.64 \\
OursEnhancer (DepthPro) & 0.205 & 0.236 & 0.175 & 18.17 & 65.50 & 6.77 & 92.54 & 6.00 & 94.53 \\
\addlinespace
DAV3 & 0.214 & 0.261 & 0.167 & 60.81 & 0.47 & 6.67 & 92.06 & 6.22 & 93.79 \\
OursEnhancer (DAV3) & 0.218 & 0.275 & 0.162 & 60.80 & 0.46 & 6.67 & 92.13 & 6.23 & 93.84 \\
\bottomrule
\end{tabular}%
}

    \caption{\textbf{Additional boundary results for OursEnhancer.} We compare MoGe2, DepthPro, and DAV3 with their corresponding OursEnhancer variants. For all three base regressors, adding MonoManiac reduces P2T, consistently improving the localization of predicted boundary geometry relative to the ground truth. Since flying pixels correspond to predicted 3D points displaced away from the true occlusion-boundary geometry, this reduction in P2T is consistent with the Anti-Flying-Pixel capability of the enhancer. Conversely, T2P increases, indicating reduced coverage of the ground-truth boundary geometry. OursEnhancer (MoGe2) achieves the best CD among the six evaluated configurations. We additionally report the remaining boundary and standard depth metrics for completeness.}
    \label{tab:enhancer_boundary_results}
\end{table*}

\section{Additional Qualitative Results}
\subsection{Consequences of Flying Pixels and Compromised Surface Smoothness for Surface Reconstruction Applications}
\label{sec:suppl_surf_smoothness}

\begin{figure*}[t]
  \centering
   \includegraphics[width=1.0\textwidth]{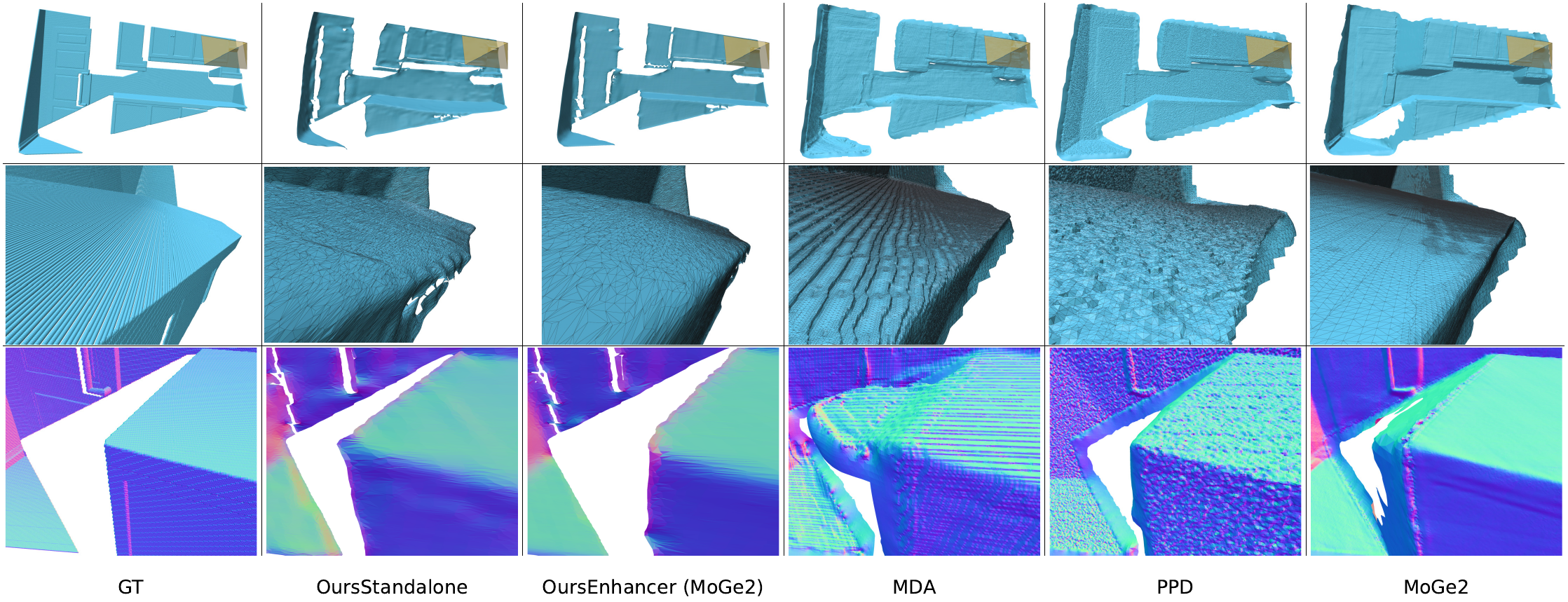}

   \caption{Comparison of meshes directly available from our method's predictions (columns 2 and 3) vs. meshes reconstructed using Poisson Surface Reconstruction~\cite{poisson} from the predicted point maps for MDA~\cite{mda}, PPD~\cite{pixel_perfect_depth} and MoGe2~\cite{moge_2} (columns 4, 5, 6). The input image comes from WMGStereo-Indoor~\cite{wmgstereo} and is the same as in Figure~\ref{fig:frontfig} from the main paper. Column 1 shows the ground-truth point map for reference (no ground truth mesh was available in the dataset). The first and second rows correspond to 3D views with a unique color, where the camera rays and position are represented by the yellow frame. The third row shows a closer inspection of surfaces, with normal visualization enabled using the Polyscope library.}
   \label{fig:mesh_views}
\end{figure*}

Figure~\ref{fig:mesh_views} compares meshes produced directly from our predictions with meshes reconstructed using Poisson Surface Reconstruction~\cite{poisson} from the point maps predicted by competing methods. For Poisson mesh reconstructions, per-point normals were first estimated from the point maps. The same parameters were then applied to all point clouds using version 18.75 of the Poisson reconstruction code\footnote{\url{https://www.cs.jhu.edu/~misha/Code/PoissonRecon/Version18.75/}}: an octree depth of 12, 2 samples per node, and a surface trimming threshold of 6. This comparison highlights three aspects. First, our method directly produces a surface representation, avoiding the need for a separate reconstruction stage after point-map prediction. Second, methods prone to flying-pixel artifacts, such as MoGe2~\cite{moge_2}, induce spurious surfaces around these erroneous points. Third, while existing anti-flying-pixel methods such as MDA~\cite{mda} and PPD~\cite{pixel_perfect_depth} reduce such artifacts, their reconstructed surfaces remain noticeably less smooth than those produced by our methods. Additional details are provided in the figure caption.

\subsection{Additional Comparisons of 3D Point Map Predictions}

\subsubsection{Comparative Analysis of Failure Cases and Remaining Flying Pixels in MonoManiac vs. MDA~\cite{mda} and PPD~\cite{pixel_perfect_depth}}

\begin{figure*}[t]
    \centering
    \includegraphics[width=0.8\textwidth]{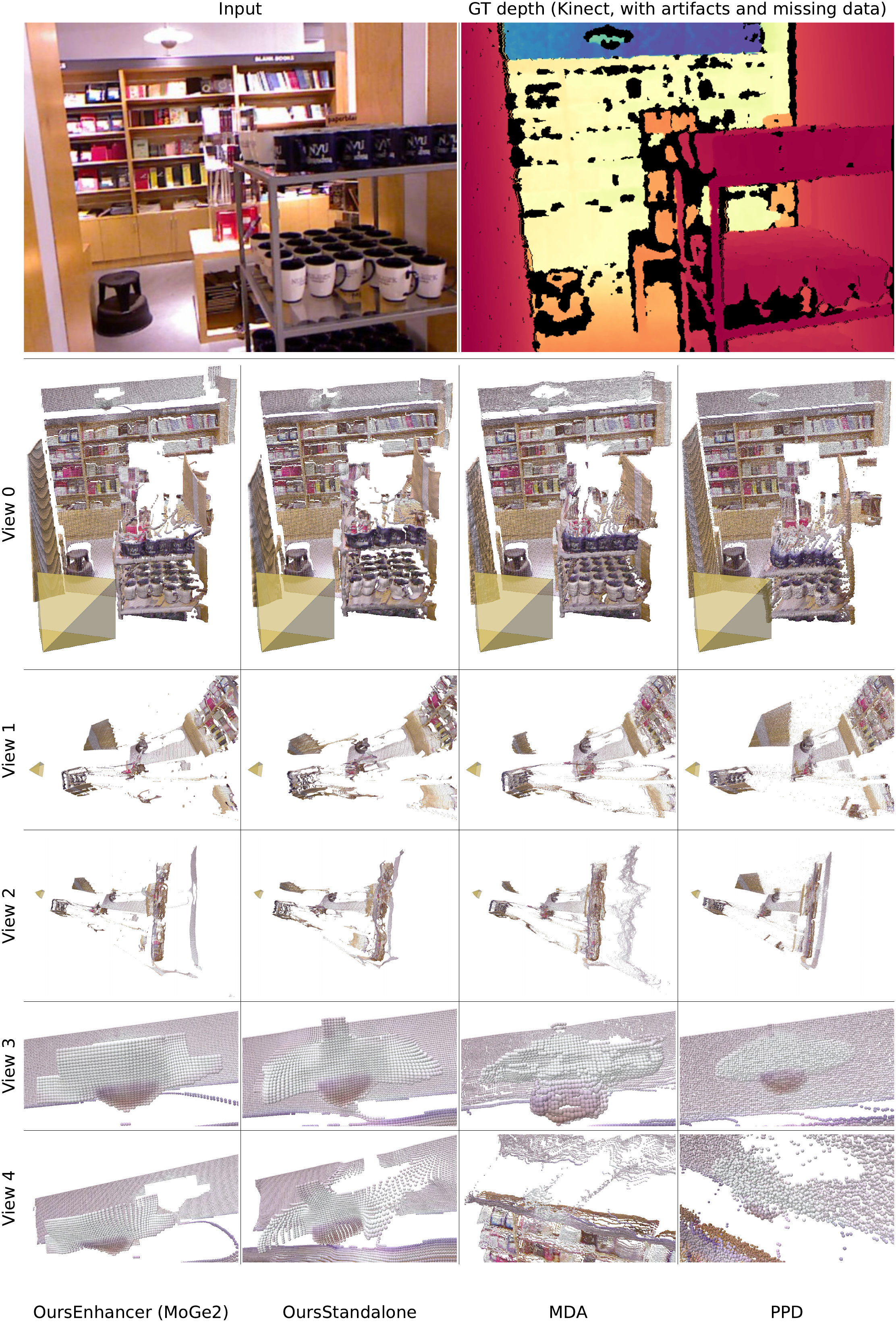}
    \caption{\textbf{Comparison on a Challenging Scene and Failure Case of MonoManiac.} The first row shows the input RGB image from NYU-Depth-V2~\cite{nyu_depth_v2} and ground-truth depth. The following rows show five views of the reconstructed point clouds obtained after optimal scale-and-shift alignment of the predicted $z$-depth to the ground truth and projection along the camera rays, for OursEnhancer (MoGe2), OursStandalone, MDA, and PPD. Views 0--2 use the same viewpoint across all methods. Views 3--4 focus on the lamp region discussed in the failure-case analysis; because the reconstructed lamp does not appear at exactly the same spatial location in all point clouds, the viewpoint is adjusted separately for each method to capture the lamp as clearly as possible.}
    \label{fig:failure_case_nyu97}
\end{figure*}

\noindent \textbf{Reduced Flying-Pixel Proportion on Challenging Scenes.} In \cref{fig:failure_case_nyu97}, we show reconstructed point clouds obtained after optimal scale-and-shift alignment of the predicted $z$-depth to the ground truth, followed by projection along the camera rays. In this challenging scene, we observe substantially fewer flying pixels for OursStandalone and OursEnhancer (MoGe2) than for PPD and MDA. A precise comparison is difficult because no flying-pixel-free ground-truth point cloud is available for this NYU-Depth-V2 sample. Compared with our methods, MDA exhibits a similar prevalence of flying-pixel artifacts on simpler scenes such as in \cref{fig:frontfig} of the main paper, but substantially more flying pixels on more complex scenes such as those in \cref{fig:depth_and_pcd_views_suppl} of the main paper and \cref{fig:failure_case_nyu97}.

\noindent \textbf{Failure Case Analysis.} The last two rows of \cref{fig:failure_case_nyu97} highlight an informative failure case of OursStandalone. These rows show two views of a lamp attached to the ceiling. OursStandalone makes a connectivity error in this region, incorrectly connecting a graph node on the lamp to a node on the wall above the bookcase. Because the reconstruction interprets this connection as a continuous surface, pixels between the two nodes are interpolated, producing a localized but substantial set of flying pixels. PPD and MDA also struggle around the lamp and produce numerous flying pixels in this region. In contrast, OursEnhancer (MoGe2) correctly separates the lamp from the wall and does not exhibit the same flying-pixel structure. A plausible explanation is that its estimated lamp depth places the lamp farther from the wall, causing the erroneous candidate connection to become disproportionately long and therefore to be rejected by the graph-interpolation logic.

\noindent \textbf{Remaining Flying Pixels in Ours vs. MDA.} The errors in \cref{fig:failure_case_nyu97} also illustrate a pattern that we observe across many of our qualitative point-cloud comparisons. MonoManiac tends to produce flying-pixel artifacts in fewer boundary neighborhoods overall. However, when it makes an incorrect connectivity prediction, the resulting error can contain a comparatively large number of flying pixels concentrated within a localized region. This behavior follows naturally from the representation: once two nodes are predicted to be connected, the reconstruction interpolates a surface between them. In contrast, methods such as MDA can exhibit flying pixels across a larger number of boundary regions while producing less spatially concentrated artifacts at some individual failure locations. These behaviors represent different error profiles, each of which may be better suited to different downstream applications.

\subsubsection{Surface Smoothness}

Across the point-cloud visualizations in \cref{fig:failure_case_nyu97,fig:raw_vs_aligned_point_clouds,fig:canny_metric_limitations}, we consistently observe the same surface-smoothness pattern discussed in Sec.~\ref{sec:experiments} of the main paper: PPD~\cite{pixel_perfect_depth} produces noticeably noisy or irregular surfaces, MDA~\cite{mda} produces less noisy but still visibly irregular surfaces, while our standalone and enhancer methods produce substantially smoother surfaces. At the current level of performance, these qualitative differences are readily observable in the reconstructed point clouds. However, as methods improve on this aspect, quantitative metrics specifically designed to measure surface smoothness will become increasingly important and represent a useful direction for future work.

\subsubsection{Zero-Shot Outdoor Prediction Attempt}
\label{sec:zero_shot_outdoor_prediction}
\begin{figure*}[t]
    \centering
    \includegraphics[width=\textwidth]{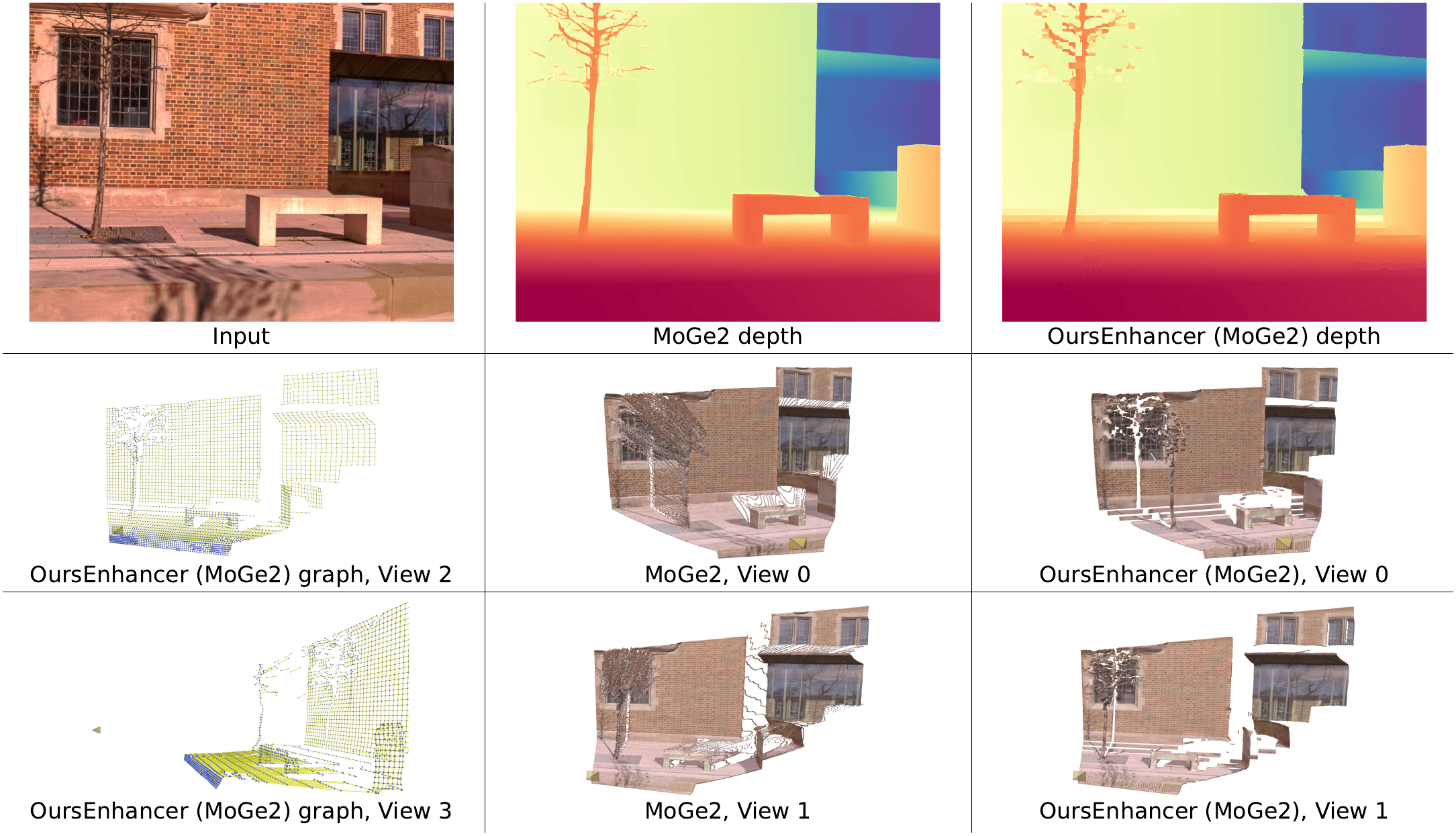}
    \caption{\textbf{Zero-shot outdoor prediction on DIODE.} The first row shows the input image and the predicted $z$-depth maps of MoGe2 and OursEnhancer (MoGe2). The following rows show two views of the graph predicted by OursEnhancer (MoGe2), together with corresponding point-cloud views for MoGe2 and OursEnhancer (MoGe2). Despite the outdoor domain shift, MonoManiac produces a coherent graph over much of the scene and substantially reduces flying-pixel artifacts relative to the underlying MoGe2 prediction. We discuss the observed failure cases in \cref{sec:zero_shot_outdoor_prediction}.}
    \label{fig:diode_outdoor_moge2_enhancer}
\end{figure*}

Although MonoManiac was not trained on outdoor data, \cref{fig:diode_outdoor_moge2_enhancer} shows a zero-shot prediction attempt on an outdoor scene from DIODE~\cite{diode}. Across the two point-cloud views, OursEnhancer (MoGe2) substantially reduces flying-pixel artifacts relative to MoGe2. The predicted-graph visualizations further show that MonoManiac captures much of the scene structure, including the bench, the tree trunk, and the different walls. Remaining flying pixels are visible around the trees, where graph nodes and edges are incorrectly predicted between the tree and the wall, consistent with the limitations discussed in \cref{sec:limitations_improvements}. We also observe small connectivity errors on the ground between the tree and the wall. One plausible explanation is that the model interprets the paving slabs in this region as a stair-like structure.

\subsection{Limitations of the Canny-Based Chamfer Distance Metric}
\begin{figure*}[t]
    \centering
    \includegraphics[width=0.8\textwidth]{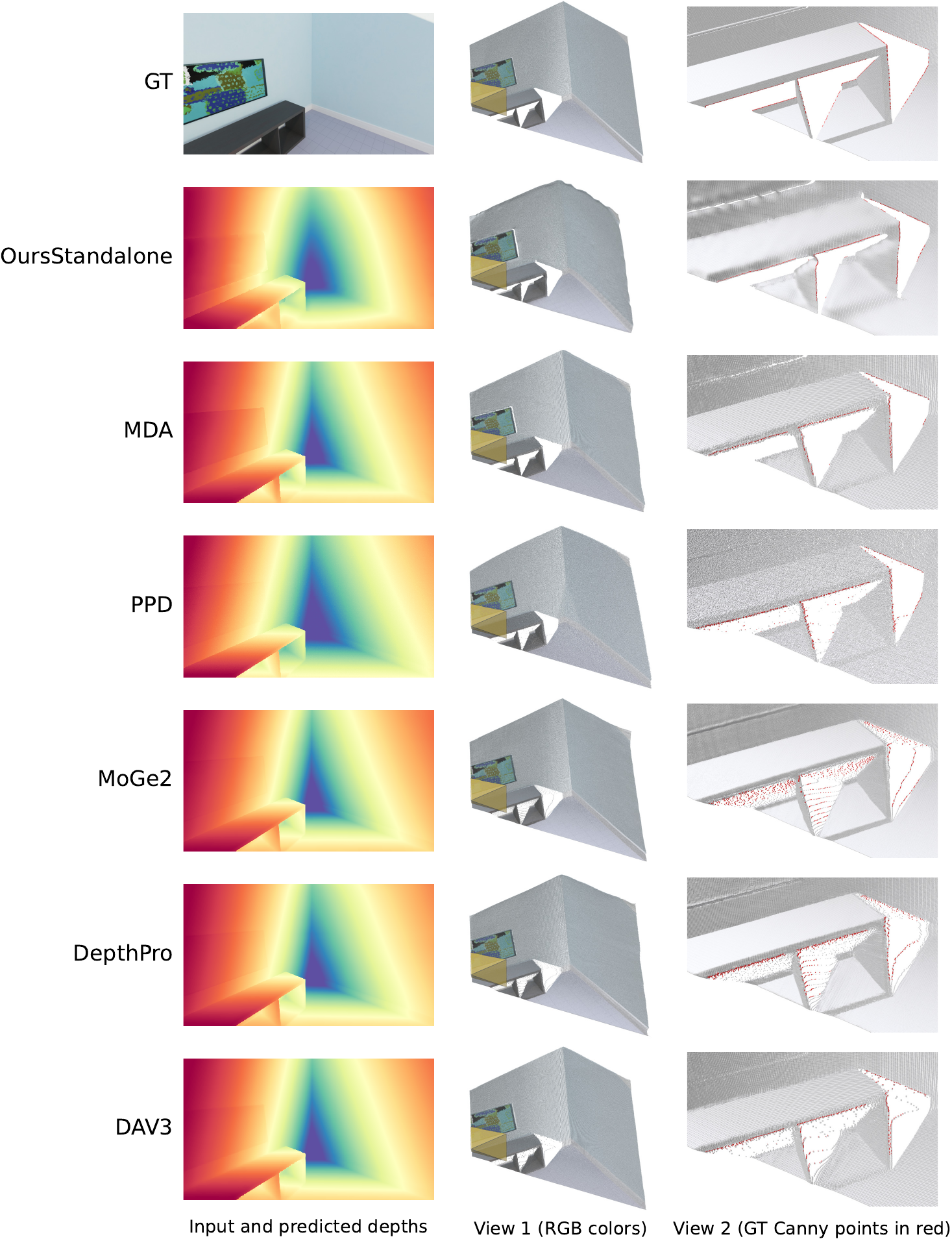}
    \caption{\textbf{Limitations of the Canny-based boundary Chamfer-distance metric.} The first column shows the input image followed by the predicted depth maps. The second column shows RGB-colored views of the corresponding reconstructed point clouds. In the third column, points whose pixel indices are selected by the ground-truth Canny boundary detector are shown in red, while all remaining points are shown in white. The selected Canny points generally lie on true depth boundaries, but they cover only a subset of the geometrically relevant boundary points. Consequently, flying-pixel artifacts outside this subset, including many visible artifacts for DepthPro and DAV3, are not captured by the metric.}
    \label{fig:canny_metric_limitations}
\end{figure*}

In \cref{fig:canny_metric_limitations}, we visualize reconstructed point clouds obtained after optimal scale-and-shift alignment of the predicted $z$-depth to the ground truth, followed by projection along the planar camera rays. We identify ground-truth Canny boundary pixels using the same procedure employed for our boundary Chamfer-distance metric in \cref{sec:experiments}, detailed in \cref{sec:metrics_calculations}. We then retain the pixel indices selected as Canny boundaries and, for every reconstructed point cloud, display the corresponding 3D points in red while rendering all remaining points in white. The visualization shows that the selected Canny points generally correspond to actual depth boundaries, indicating good precision of the boundary selection. However, many true boundary points are not selected by the Canny procedure, resulting in incomplete boundary coverage. In this sense, the current configuration has comparatively high precision but limited recall with respect to the set of geometrically relevant boundary points. We use the same Canny settings as MDA~\cite{mda} and PPD~\cite{pixel_perfect_depth} for consistency with prior work. A consequence of this limited coverage is that substantial flying-pixel artifacts can remain outside the subset of points evaluated by the Chamfer-distance metric. This is particularly visible for methods such as DepthPro and DAV3, which exhibit many flying pixels in the visualization that are not represented among the selected Canny points. These observations highlight an important limitation of the current metric and motivate future research on boundary metrics with better coverage of geometrically relevant discontinuities.

\subsection{Additional Comparisons of Depth Map Predictions and Laplacian Visualizations}
\label{sec:suppl_quali_depth_maps}

\begin{figure*}[p]
  \centering
   \includegraphics[width=1.0\textwidth]{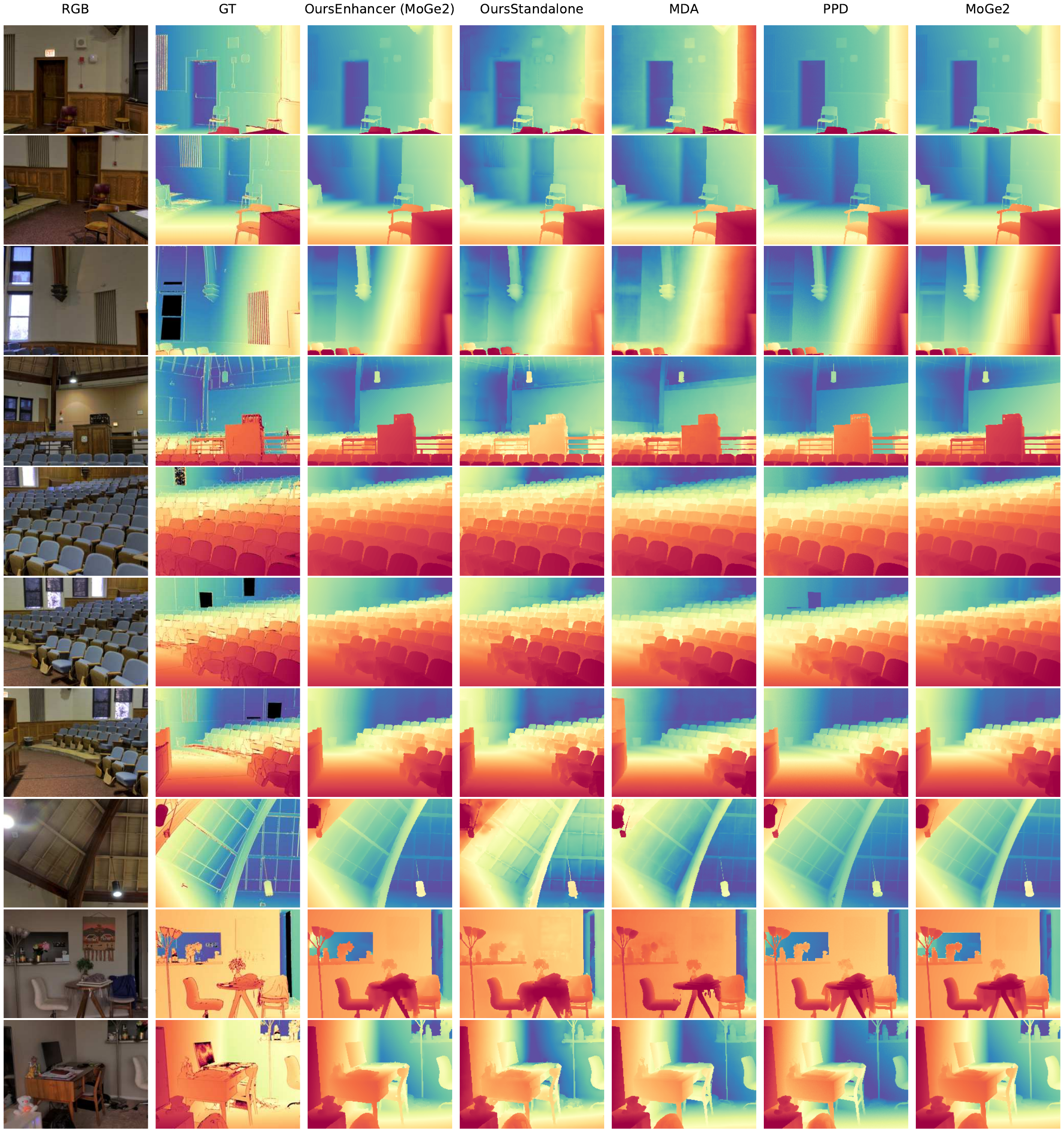}

   \caption{Visualization of normalized predicted $z$-depth maps on DIODE-Indoor~\cite{diode} (part 1). Black pixels correspond to locations marked as invalid by the ground-truth validity mask, where no ground-truth depth is available.}
   \label{fig:depth_viz_diode_1}
\end{figure*}

\begin{figure*}[p]
  \centering
   \includegraphics[width=1.0\textwidth]{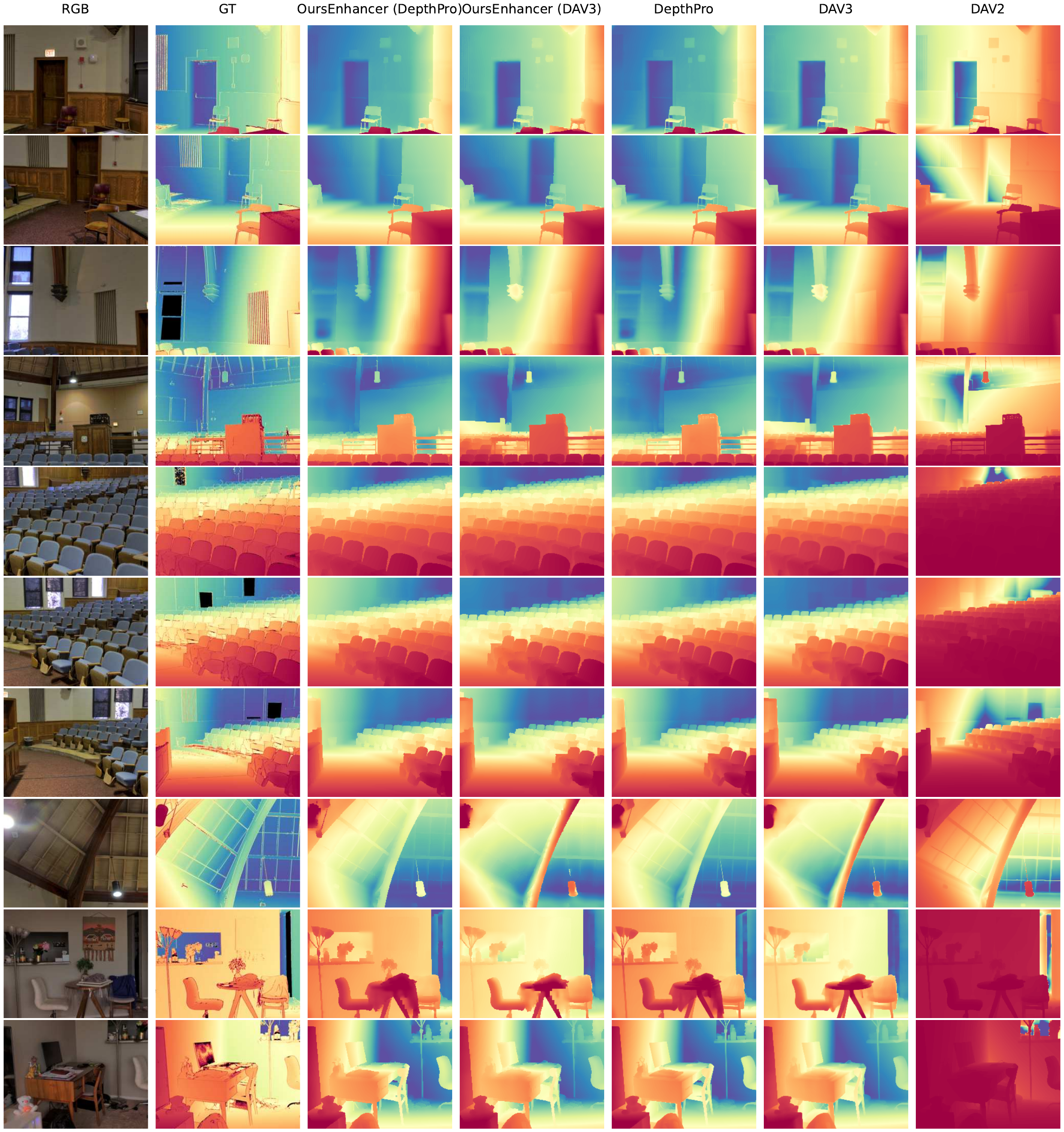}

   \caption{Visualization of normalized predicted $z$-depth maps on DIODE-Indoor~\cite{diode} (part 2). Black pixels correspond to locations marked as invalid by the ground-truth validity mask, where no ground-truth depth is available.}
   \label{fig:depth_viz_diode_2}
\end{figure*}

\begin{figure*}[p]
  \centering
   \includegraphics[width=1.0\textwidth]{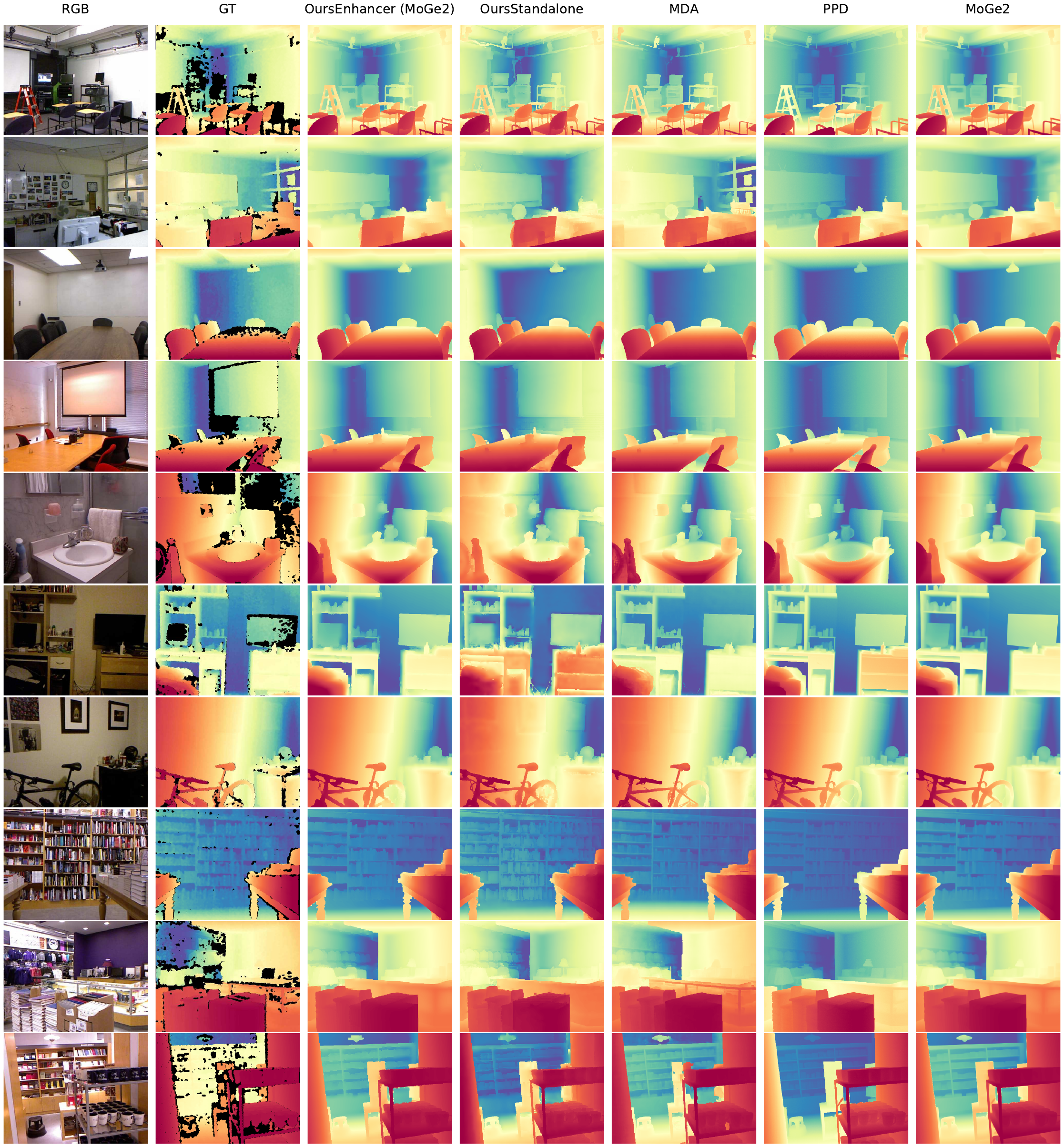}

   \caption{Visualization of normalized predicted $z$-depth maps on NYU-Depth-V2~\cite{nyu_depth_v2} (part 1). Black pixels correspond to locations marked as invalid by the ground-truth validity mask, where no ground-truth depth is available.}
   \label{fig:depth_viz_nyu_1}
\end{figure*}

\begin{figure*}[p]
  \centering
   \includegraphics[width=1.0\textwidth]{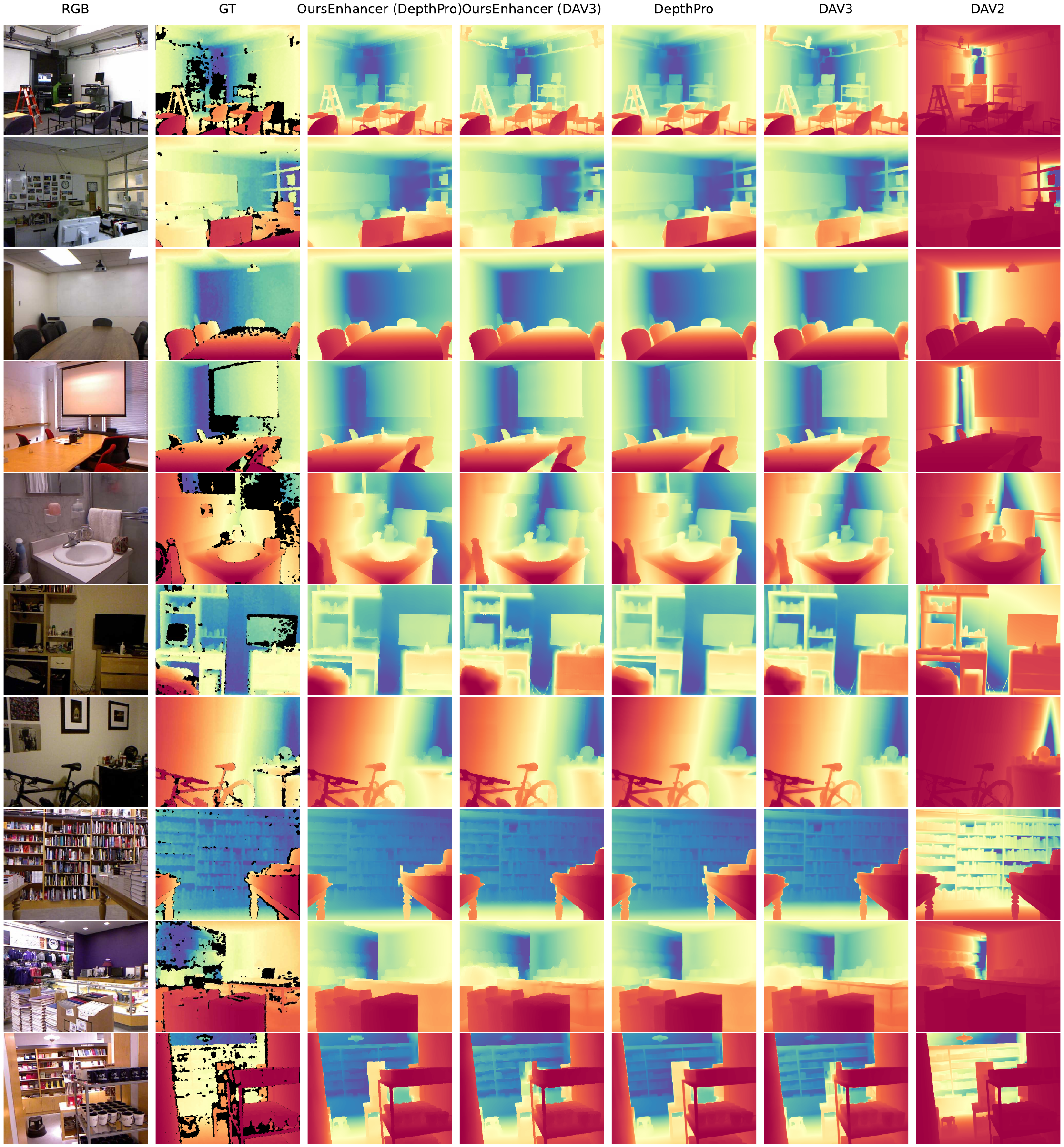}

   \caption{Visualization of normalized predicted $z$-depth maps on NYU-Depth-V2~\cite{nyu_depth_v2} (part 2). Black pixels correspond to locations marked as invalid by the ground-truth validity mask, where no ground-truth depth is available.}
   \label{fig:depth_viz_nyu_2}
\end{figure*}

\begin{figure*}[p]
  \centering
   \includegraphics[width=1.0\textwidth]{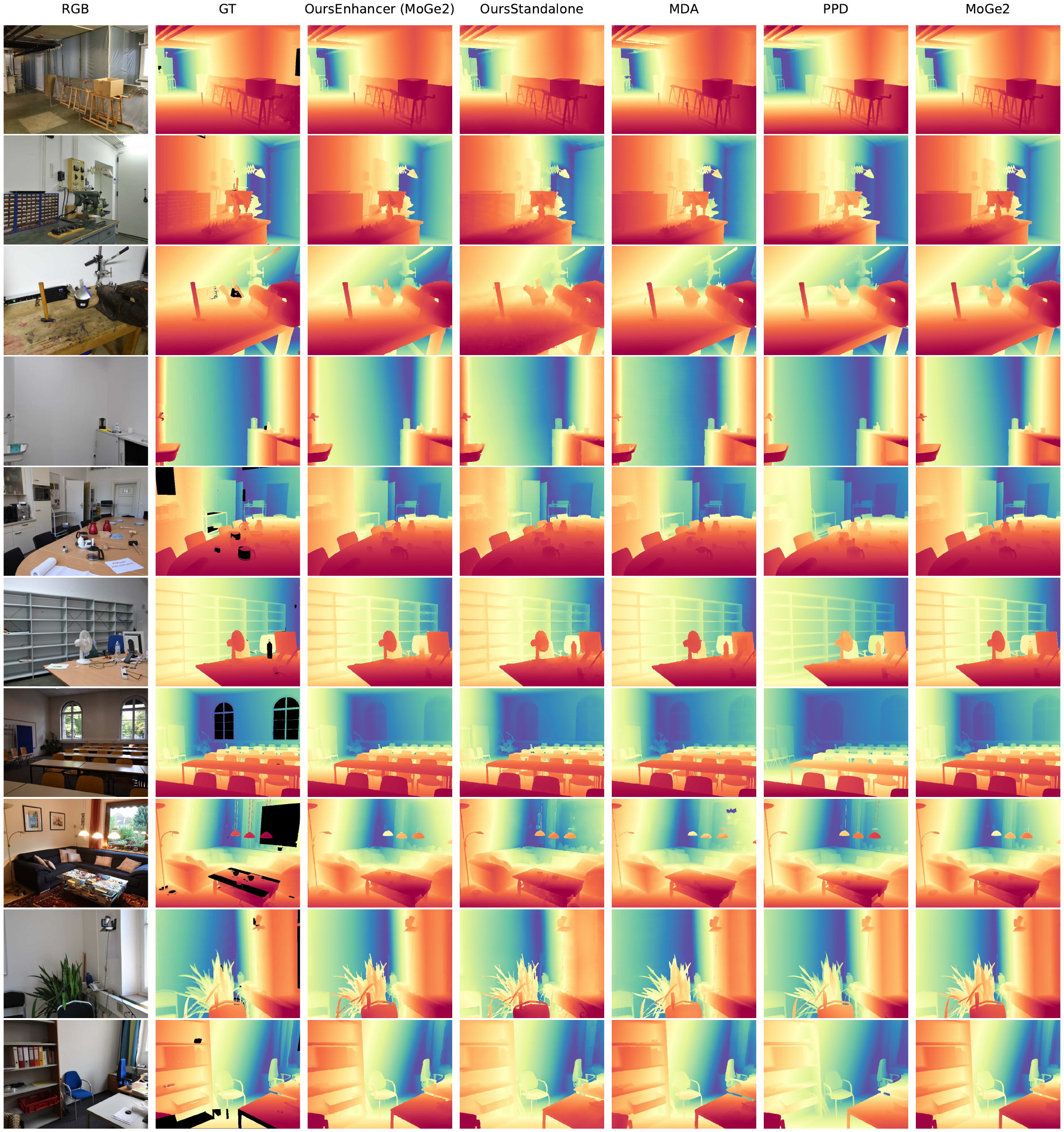}

   \caption{Visualization of normalized predicted $z$-depth maps on iBims-1~\cite{ibims_1} (part 1). Black pixels correspond to locations marked as invalid by the ground-truth validity mask, where no ground-truth depth is available.}
   \label{fig:depth_viz_ibims_1}
\end{figure*}

\begin{figure*}[p]
  \centering
   \includegraphics[width=1.0\textwidth]{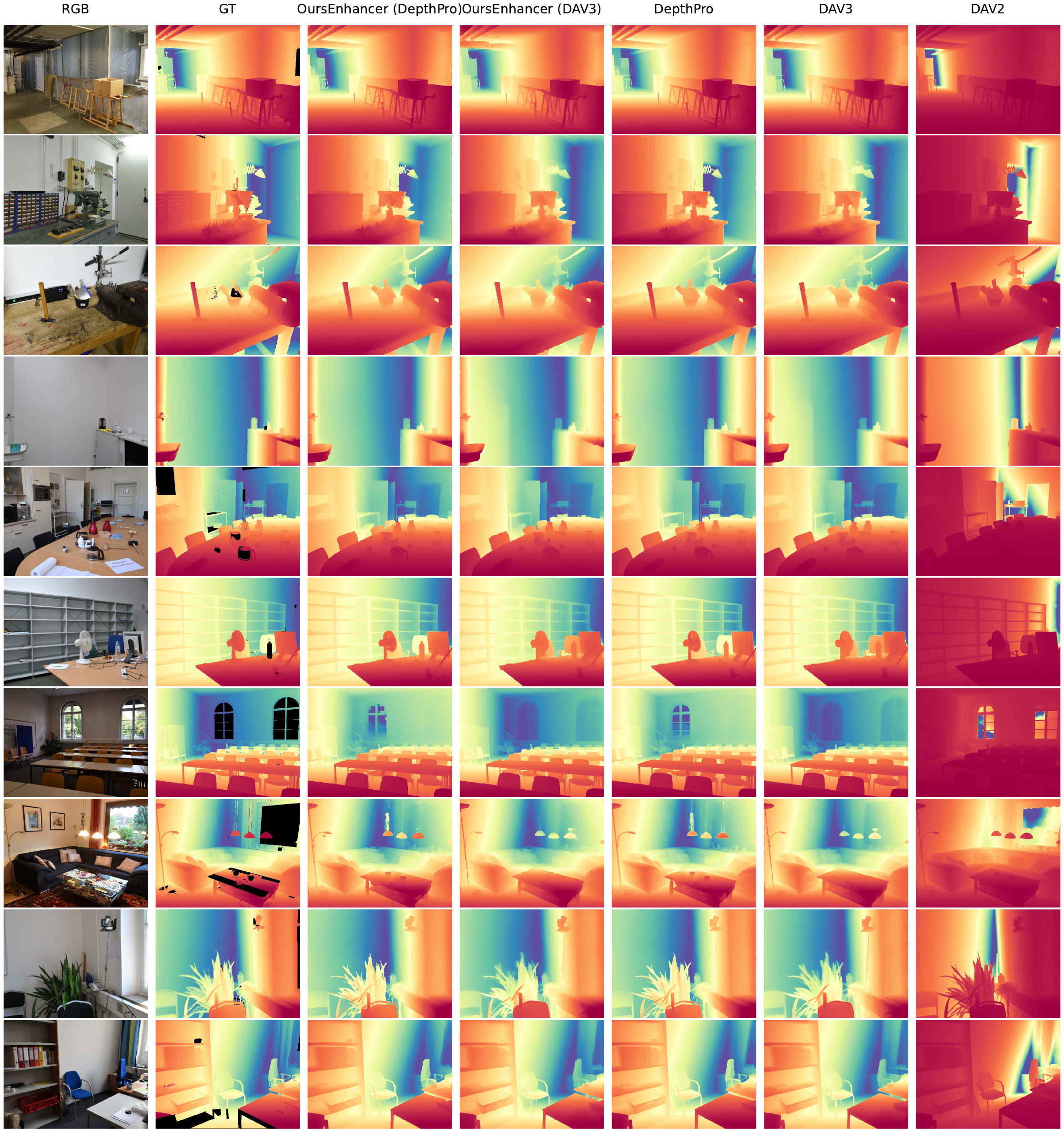}

   \caption{Visualization of normalized predicted $z$-depth maps on iBims-1~\cite{ibims_1} (part 2). Black pixels correspond to locations marked as invalid by the ground-truth validity mask, where no ground-truth depth is available.}
   \label{fig:depth_viz_ibims_2}
\end{figure*}

\begin{figure*}[p]
  \centering
   \includegraphics[width=1.0\textwidth]{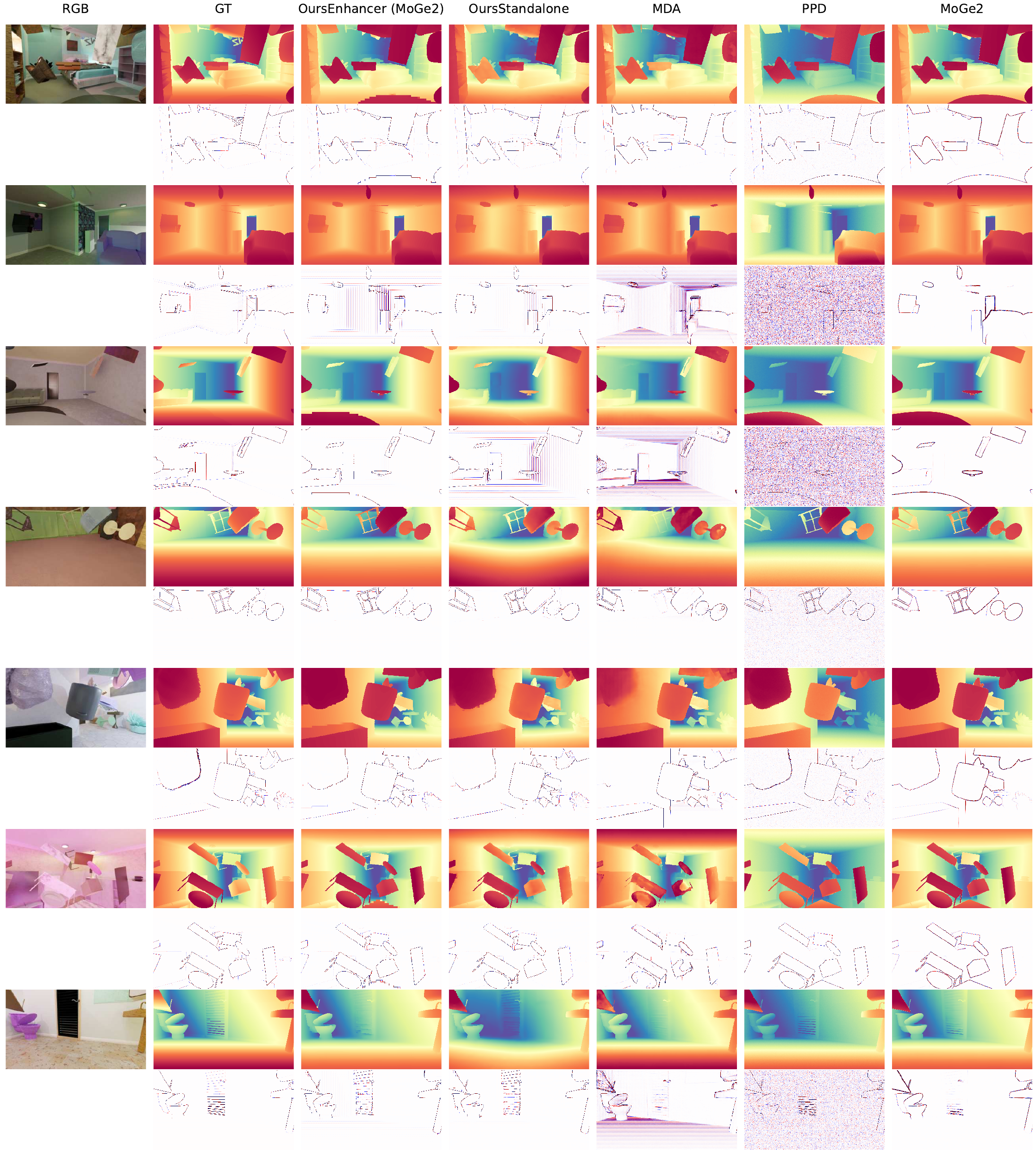}

   \caption{Visualization of normalized predicted $z$-depth maps and corresponding depth Laplacians on WMGStereo-Indoor~\cite{wmgstereo} (part 1).}
   \label{fig:depth_lplc_viz_wmg_1}
\end{figure*}

\begin{figure*}[p]
  \centering
   \includegraphics[width=1.0\textwidth]{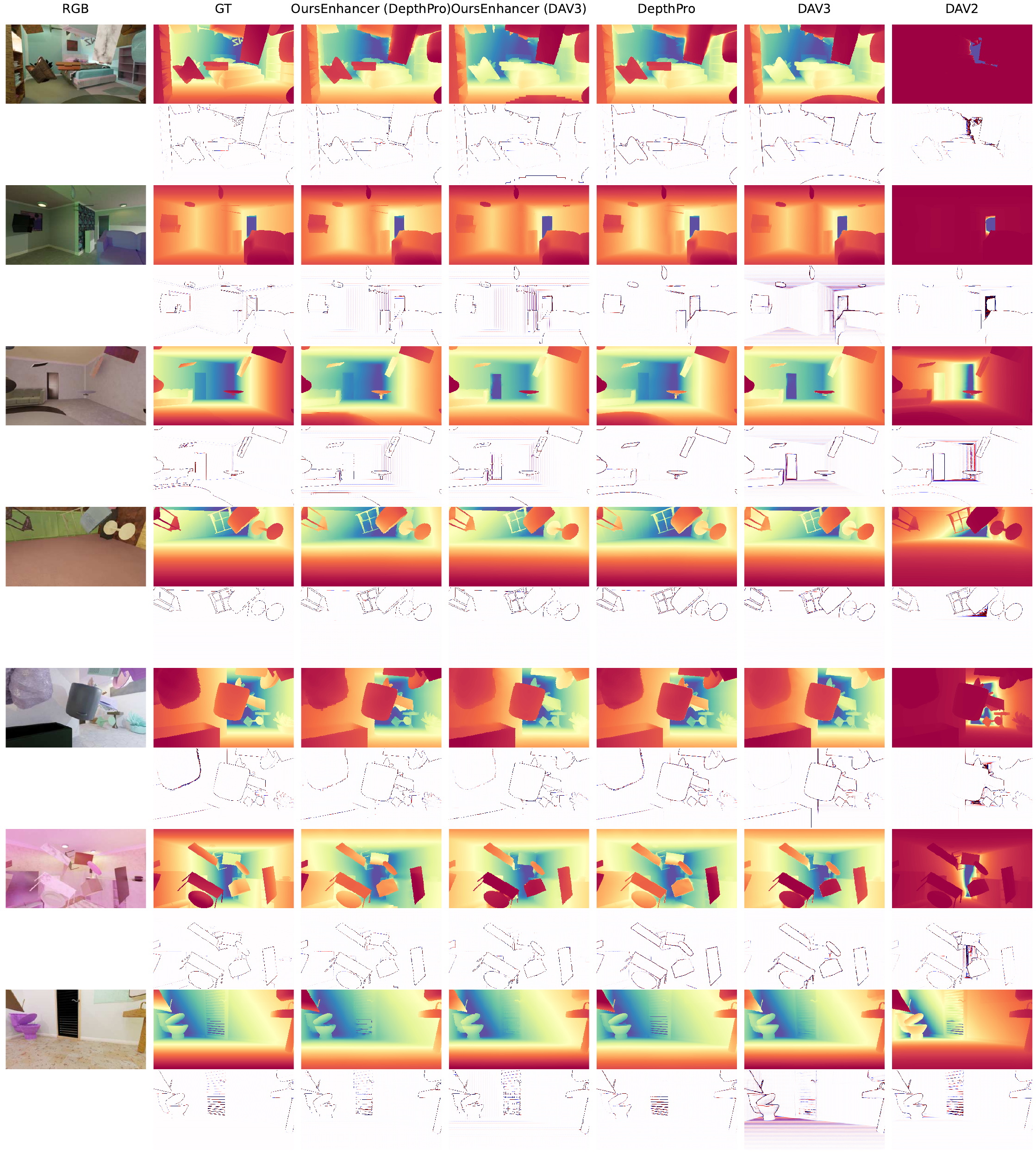}

   \caption{Visualization of normalized predicted $z$-depth maps and corresponding depth Laplacians on WMGStereo-Indoor~\cite{wmgstereo} (part 2).}
   \label{fig:depth_lplc_viz_wmg_2}
\end{figure*}

\noindent \textbf{Depth Map Predictions.} In \cref{fig:depth_viz_diode_1,fig:depth_viz_diode_2,fig:depth_viz_nyu_1,fig:depth_viz_nyu_2,fig:depth_viz_ibims_1,fig:depth_viz_ibims_2,fig:depth_lplc_viz_wmg_1,fig:depth_lplc_viz_wmg_2}, we provide additional qualitative comparisons of the predicted depth maps across DIODE-Indoor~\cite{diode}, NYU-Depth-V2~\cite{nyu_depth_v2}, iBims-1~\cite{ibims_1}, and WMGStereo-Indoor~\cite{wmgstereo}. We visualize normalized $z$-depth using the same procedure for all methods. For each predicted depth map $z$, we compute the 1st and 99th percentiles over all image pixels,
\begin{equation}
\begin{aligned}
    & z_{\min} = \operatorname{perc}_{1}\!\left(\{z_p\}_{p}\right), \\
    & z_{\max} = \operatorname{perc}_{99}\!\left(\{z_p\}_{p}\right),
\end{aligned}
\end{equation}
and normalize each pixel as
\begin{equation}
    \tilde{z}_p =
    \operatorname{clip}\!\left(
        \frac{z_p-z_{\min}}
        {\max(z_{\max}-z_{\min},10^{-8})},
        0,1
    \right).
\end{equation}
We then map $\tilde{z}$ through the Spectral colormap. For ground-truth depth maps, pixels marked as invalid by the ground-truth validity mask, corresponding to locations where no ground-truth depth is available, are displayed in black. The percentile-based normalization provides useful color variation across the depth range while reducing the influence of extreme values. The same normalization and colormap procedure is applied to all methods, with the percentile bounds computed independently for each predicted depth map. DAV2 is a notable case because its predicted $z$-depth can span a substantially larger range than the other methods after converting its relative inverse-$z$-depth prediction back to $z$-depth. In particular, small inverse-depth values can map to very large depths, which expands the visualized depth range and compresses the color variation over nearer regions. Consequently, the comparatively less informative color variation of DAV2 in these figures should not by itself be interpreted as indicating lower depth-prediction quality; it is partly a consequence of applying the same visualization procedure to predictions with a different $z$-depth distribution. We include these depth-map visualizations to demonstrate MonoManiac's zero-shot generalization to real-world data, where it produces predictions that are competitive with the other state-of-the-art methods while preserving fine-grained scene details. However, conventional 2D depth-map visualizations are not particularly well suited to assessing the two properties of primary interest in this work: flying-pixel artifacts and surface smoothness. Differences in these properties can be difficult to perceive directly from colorized depth maps, even when they have substantial consequences for the reconstructed 3D geometry. For this reason, we place particular emphasis throughout the paper on point-map visualizations, Laplacian visualizations, and mesh reconstructions, which make these geometric properties more directly observable.

\noindent \textbf{Laplacian Visualization.} In \cref{fig:depth_lplc_viz_wmg_1,fig:depth_lplc_viz_wmg_2}, we additionally visualize the Laplacian of the predicted $z$-depth on WMGStereo-Indoor~\cite{wmgstereo}. This provides a convenient way to analyze flying-pixel behavior directly in a 2D visualization, without requiring inspection of the reconstructed 3D point cloud. Specifically, we compute the discrete Laplacian of the predicted $z$-depth using the standard five-point finite-difference stencil. For each interior pixel $(i,j)$,
\begin{equation}
    L_{i,j}
    =
    z_{i-1,j}
    +
    z_{i+1,j}
    +
    z_{i,j-1}
    +
    z_{i,j+1}
    -
    4z_{i,j},
\end{equation}
where $L$ denotes the resulting Laplacian response. We define $\mathcal{V}_L$ as the set of pixels for which all depth values required by this local finite-difference stencil are valid. We compute
\begin{equation}
    s = \max\!\left(
        \operatorname{perc}_{99}
        \left(\{|L_p| \mid p\in\mathcal{V}_L\}\right),
        10^{-8}
    \right),
\end{equation}
and transform each valid response as
\begin{equation}
    \tilde{L}_p =
    \operatorname{sign}(L_p)
    \left(\frac{|L_p|}{s}\right)^2.
\end{equation}
We visualize $\tilde{L}$ with a diverging blue--white--red colormap over the range $[-1,1]$, such that values outside this range saturate at the corresponding endpoint color. The percentile normalization reduces the influence of extreme responses, while the quadratic magnitude transformation emphasizes the strongest local second-order depth variations.

When inspected at high zoom, a sharp depth discontinuity produces a thin pair of responses with opposite signs, visualized in blue and red. Such thin responses are clearly visible around depth discontinuities for MDA~\cite{mda} and both of our methods in the WMGStereo-Indoor visualizations. In contrast, when the transition between foreground and background extends over multiple pixels, the corresponding Laplacian response becomes spatially thicker. Such thick responses therefore provide a convenient visual indication of flying-pixel regions, as is particularly visible for DepthPro~\cite{depth_pro}.

\clearpage

\clearpage

\clearpage

\clearpage

\clearpage

\clearpage

\clearpage

\clearpage

\section{Additional Benchmark Details}
\subsection{Benchmark Datasets}

\noindent Table~\ref{tab:benchmark_datasets} summarizes the acquisition method, sample count, and preprocessing policy for each benchmark dataset. Our zero-shot benchmark comprises three real-world datasets (NYU-Depth-V2~\cite{nyu_depth_v2}, DIODE-Indoor~\cite{diode}, and iBims-1~\cite{ibims_1}), as well as one synthetic dataset, WMGStereo-Indoor~\cite{wmgstereo}. We include real-world datasets to evaluate generalization beyond the synthetic HyperSim~\cite{hypersim} data used for training. However, 
their acquisition processes introduce numerous missing depth values near occlusion boundaries, visible as black pixels in the ground-truth depth maps in Section~\ref{sec:suppl_quali_depth_maps}. Additionally, the non-missing values near occlusion boundaries often contain flying-pixel artifacts caused by interpolation during acquisition. These two issues make these datasets unsuitable for reliably evaluating depth-boundary accuracy. 
We therefore rely on WMGStereo-Indoor for boundary evaluation, as its synthetic ground truth provides well-defined depth discontinuities.
Furthermore, its randomly generated flying objects substantially increase the number and diversity of depth discontinuities, making it particularly challenging for depth-estimation methods. WMGStereo-Indoor is also less commonly used as training data than established benchmarks such as HyperSim, reducing the likelihood of overlap with the training data of methods pretrained on large collections of datasets. Importantly, unlike PPD~\cite{pixel_perfect_depth}, we do not benchmark on the official HyperSim test split for three reasons:
\begin{itemize}
    \item We use this split as our validation set during training and therefore cannot use it as an independent test set.
    \item Evaluation on HyperSim would not constitute a strict zero-shot setting for methods trained on other HyperSim splits.
    \item For some evaluated methods, including DAV2 and MoGe2, HyperSim is part of the training data. Since PPD uses frozen DAV2 or MoGe2 features, evaluating it on HyperSim would consequently introduce additional training-data overlap.
\end{itemize}

\noindent For the three real-world datasets, we largely follow the sample-selection protocol used in the MoGe2 benchmark, with a small additional filtering criterion for NYU-Depth-V2. The resulting selection policy for each dataset is:

\noindent \textbf{DIODE-Indoor}: we use only the validation split, following MoGe2, and restrict evaluation to indoor samples.

\noindent \textbf{NYU-Depth-V2}: we use all samples except two containing fewer than 30\% valid depth pixels, based on our own filtering criterion rather than the MoGe2 protocol, resulting in 1,447 evaluated samples.

\noindent \textbf{iBims-1}: we use all 100 samples.

\noindent \textbf{WMGStereo-Indoor}: we exclude samples containing invalid pixels or depths greater than 15\,m, as we observed that such samples often contain 2D planes representing exterior regions without valid geometric depth. We then randomly select 1K samples from the remaining set using a fixed random seed of 42.

\begin{table*}[t]
    \centering
    \small
    \resizebox{\textwidth}{!}{%
    \begin{tabular}{lcccc}
        \toprule
        Dataset & Type / Acquisition & Split / Selection & Preprocessing & Processed Samples \\
        \midrule
        NYU-Depth-V2~\cite{nyu_depth_v2}
        & Real / Microsoft Kinect v1
        & Full labeled set
        & Exclude samples with $<30\%$ valid depth pixels
        & 1,447 \\

        DIODE-Indoor~\cite{diode}
        & Real / FARO laser scanner
        & Indoor validation split
        & Restrict to indoor samples
        & 325 \\

        iBims-1~\cite{ibims_1}
        & Real / DSLR + laser scanner
        & Full core dataset
        & No additional sample filtering
        & 100 \\

        WMGStereo-Indoor~\cite{wmgstereo}
        & Synthetic / procedural generation
        & Random subset of valid indoor samples
        & Exclude samples with invalid pixels or depths $>15\,\mathrm{m}$
        & 1,000 \\
        \bottomrule
    \end{tabular}%
    }
    \caption{Benchmark datasets and sample-selection policies for NYU-Depth-V2~\cite{nyu_depth_v2}, DIODE-Indoor~\cite{diode}, iBims-1~\cite{ibims_1}, and WMGStereo-Indoor~\cite{wmgstereo}. For the real-world datasets, we largely follow the sample-selection protocol used in the MoGe2~\cite{moge_2} benchmark, with an additional validity-based filtering criterion for NYU-Depth-V2. For WMGStereo-Indoor, we filter samples with invalid geometry before randomly selecting 1,000 samples using a fixed random seed of 42.}
    \label{tab:benchmark_datasets}
\end{table*}

\subsection{Benchmark Methods}

\subsubsection{Variants and Implementation}

For each benchmarked method in \cref{tab:quanti_boundary,tab:quanti_classical,tab:quanti_inf_cost}, we detail the weights, checkpoints, code, and configuration used. Table~\ref{tab:benchmark_methods} summarizes the evaluated model variants, parameter counts, and key output properties.

\begin{table*}[t]
    \centering
    \small
    \setlength{\tabcolsep}{4pt}
    \begin{tabularx}{\textwidth}{lX S[table-format=4.2] ccc}
        \toprule
        Method & Model / Variant & {Params. (M)} & Metric & Systematic Flying Pixels & Smooth Surfaces \\
        \midrule
        OursStandalone
        & MonoManiac
        & 878.44
        & \good{Yes}
        & \good{No}
        & \good{Yes} \\

        OursEnhancer
        & MonoManiac + MoGe2 \texttt{ViT-L}
        & 1209.34
        & \good{Yes}
        & \good{No}
        & \good{Yes} \\

        MDA~\cite{mda}
        & \texttt{mda\_mog\_sky\_l2}
        & 1355.73
        & \bad{No}
        & \good{No}
        & \bad{No} \\

        PPD~\cite{pixel_perfect_depth}
        & MoGe2-based (1024$\times$768)
        & 830.74
        & \bad{No}
        & \good{No}
        & \bad{No} \\
        
        DepthPro~\cite{depth_pro}
        & Official model
        & 951.99
        & \good{Yes}
        & \bad{Yes}
        & \good{Yes} \\

        MoGe2~\cite{moge_2}
        & \texttt{ViT-L}
        & 330.90
        & \good{Yes}
        & \bad{Yes}
        & \good{Yes} \\
        
        Depth-Anything-V2~\cite{depth_anything_v2}
        & \texttt{ViT-L}
        & 335.32
        & \bad{No}
        & \bad{Yes}
        & \good{Yes} \\

        Depth-Anything-V3~\cite{dav3}
        & \texttt{DA3-LARGE-1.1}
        & 410.94
        & \bad{No}
        & \bad{Yes}
        & \good{Yes} \\
        \bottomrule
    \end{tabularx}
    \caption{Model variants, parameter counts, metric-depth capabilities, systematic flying-pixel behavior, and surface smoothness of the benchmarked methods. OursEnhancer inherits the metric capability of the enhanced estimator. For DAV2 and DAV3, metric alignment modules exist but require an additional checkpoint; the variants evaluated here are non-metric. Importantly, for non-metric models/variants (PPD, MDA, DAV2, DAV3), the parameter counts reported in the table do not include the additional metric-alignment model required to obtain metric 3D point maps. The total parameter count required for metric 3D prediction is therefore substantially higher. \good{Green} indicates the desirable property in each column (metric capability, absence of systematic flying pixels, or smooth surfaces), while \bad{red} indicates the undesirable property.}
    \label{tab:benchmark_methods}
\end{table*}

\begin{table*}[t]
    \centering
    \small
    \setlength{\tabcolsep}{3pt}
    \begin{tabularx}{\textwidth}{|l|X|X|X|}
        \Xhline{1.2pt}
        \textbf{Method} & \textbf{Model / Variant} & \textbf{VFMs Involved} & \textbf{Depth-Training Samples} \\
        \Xhline{1.2pt}
        OursStandalone
        & MonoManiac
        & DINOv3 \texttt{ViT-H+/16}
        & 25K (MonoManiac)\\
        \hline

        OursEnhancer
        & MonoManiac + MoGe2 \texttt{ViT-L}
        & DINOv3 + DINOv2 \texttt{ViT-L/14} (via MoGe2)
        & 25K (MonoManiac) + 8.9M (MoGe2) \\
        \hline

        MDA~\cite{mda}
        & \texttt{mda\_mog\_sky\_l2} (based on DA3 Giant)
        & DINOv2 \texttt{ViT-g/14} (via DA3 Giant)
        & 480K sample presentations from the DAV3 training mix \\
        \hline

        PPD~\cite{pixel_perfect_depth}
        & MoGe2-based (1024$\times$768)
        & DINOv2 \texttt{ViT-L/14} (via MoGe2)
        & 124.5K (PPD) + 8.9M (MoGe2) \\
        \hline

        DepthPro~\cite{depth_pro}
        & Official model
        & DINOv2 \texttt{ViT-L/14}
        & $\sim$6M \\
        \hline
        
        MoGe2~\cite{moge_2}
        & \texttt{ViT-L}
        & DINOv2 \texttt{ViT-L/14}
        & 8.9M \\
        \hline
        
        Depth-Anything-V2~\cite{depth_anything_v2}
        & \texttt{ViT-L}
        & DINOv2 \texttt{ViT-L/14}
        & 595K (teacher) + $>62$M (student) \\
        \hline
        
        Depth-Anything-V3~\cite{dav3}
        & \texttt{DA3-LARGE-1.1}
        & DINOv2 \texttt{ViT-L/14}
        & Unreported (teacher) + $>1.2$M (student) \\
        \Xhline{1.2pt}
    \end{tabularx}
    \caption{Vision foundation models (VFMs) and depth-training data underlying the evaluated checkpoints. For methods combining multiple pretrained components or training stages, the corresponding depth-training data are reported separately. Where the original work does not provide a consolidated depth-training sample count, we use the counts reported in the MoGe2 supplementary material.}
    \label{tab:benchmark_training_data}
\end{table*}

\noindent \textbf{OursStandalone.} See Sec.~\ref{sec:training_details} of the main paper and Sec.~\ref{sec:suppl_training_details}.

\noindent \textbf{OursEnhancer.} 
The same trained MonoManiac network as in OursStandalone is employed. MoGe2 serves as the regressor to be enhanced in \cref{tab:quanti_classical,tab:quanti_boundary} of the main paper and \cref{tab:quanti_inf_cost}, using the same checkpoint as the MoGe2 baseline described below.

\noindent \textbf{Depth-Anything-V2}~\cite{depth_anything_v2}. We use the \texttt{ViT-L} variant with the official pretrained checkpoint. Inputs are resized following the original Depth Anything V2 preprocessing, with a target size of 518 pixels while preserving aspect ratio and constraining spatial dimensions to multiples of 14. Predictions are produced as relative inverse depth maps and resized back to the original image resolution using nearest-neighbor interpolation.

\noindent \textbf{Depth-Anything-V3}~\cite{dav3}. The \texttt{DA3-LARGE-1.1} model with the official pretrained weights is employed. Inference is performed at a processing resolution of 504 pixels using the official upper-bound resize policy. The predicted depth maps are resized back to the original image resolution using nearest-neighbor interpolation.

\noindent \textbf{DepthPro}~\cite{depth_pro}.
Inference relies on the official DepthPro pretrained model and checkpoint. Camera focal length is computed from the ground-truth camera rays and provided to the model at inference time. Final depth maps are resized using nearest-neighbor interpolation.

\noindent \textbf{MoGe2}~\cite{moge_2}. We use the MoGe2 \texttt{ViT-L} model with the official pretrained checkpoint. Inference is performed with resolution level 9, automatic token selection, FP16 enabled, projection enforced, and masking disabled. We do not provide an external field of view.

\noindent \textbf{Modeling-Depth-Ambiguity (MDA)}~\cite{mda}. The \texttt{mda\_mog\_sky\_l2} configuration and checkpoint \texttt{DA3\_MOG\_Sky\_LogL2.ckpt} are employed, with the official sky post-processing enabled. Inputs are processed at a maximum long-edge resolution of 512 pixels using the official MDA preprocessing. We do not provide camera intrinsics or extrinsics as network inputs, disable output normalization, and resize the predicted depth maps back to the original image resolution using nearest-neighbor interpolation.

\noindent \textbf{Pixel-Perfect-Depth (PPD)}~\cite{pixel_perfect_depth}. The MoGe2-based PPD model trained at 1024$\times$768 resolution is selected, with MoGe2 serving as its semantic model. Inference follows the authors' procedure with four sampling steps, and predictions are resized to the original image resolution using nearest-neighbor interpolation. This variant is preferred over the DAV2-based version because the authors reported substantial improvements with the MoGe2-based model in a GitHub update released after the original paper.

\subsubsection{Comparison of Parameter Counts and Training Data Scale}

\noindent \textbf{Parameter Counts.} Table~\ref{tab:benchmark_methods} reports the parameter counts associated with each benchmarked method. Among the reported variants, Anti-flying-pixel methods have relatively large and comparable parameter counts, ranging from 831M for PPD to 1356M for MDA. The remaining reported variants are generally smaller, around 300M--400M parameters, with the exception of DepthPro at 952M.

\noindent \textbf{Training Data Scale.} Table~\ref{tab:benchmark_training_data} reports the amount of depth-training data involved in each benchmarked method. For methods combining multiple pretrained components or training stages, the corresponding depth-training data are reported separately. OursStandalone uses only 25K depth-training samples, substantially fewer than the other benchmarked methods. MDA performs 480K depth-training sample presentations, approximately 19 times the number of samples used to train OursStandalone, while PPD uses approximately five times more samples for its own training, in addition to the 8.9M samples used to train its MoGe2 component. DepthPro and MoGe2 involve approximately 240 and 356 times more depth-training samples, respectively. Notably, OursStandalone achieves state-of-the-art results without relying on a pretrained depth model, unlike MDA and PPD. This indicates strong depth-training data efficiency and may also suggest improved generalization from limited depth supervision. However, this comparison should be interpreted with caution, as MonoManiac uses the more recent DINOv3~\cite{dinov3} vision foundation model (VFM), whereas most competing methods rely on DINOv2~\cite{dinov2}, making it difficult to isolate the contribution of the proposed method from that of the underlying VFM.

\subsection{Evaluation Metrics and Optimal Alignments}
\label{sec:metrics_calculations}

For all methods, depth and point-cloud metrics are computed using $z$-depth predictions as input. DepthPro, MoGe2, Depth-Anything-V3, MDA, and PPD directly predict $z$-depth and are therefore evaluated without conversion. OursStandalone and OursEnhancer instead predict Euclidean depth. For these methods, we first reconstruct the 3D point map using the camera rays (without metric alignment) according to \cref{eq:e_depth_to_pmap}, and then extract its z-coordinate as in \cref{eq:pmap_to_z_depth}. This conversion does not introduce additional information at evaluation time, since the camera rays are already provided as input to our method and therefore suffice to deterministically recover the corresponding $z$-depth prediction.
\begin{equation}
    P_{M}^{'} = e_{\text{pred}} \odot r,
    \label{eq:e_depth_to_pmap}
\end{equation}
\begin{equation}
    z_{\text{pred}} = P_{M}'[...,2].
    \label{eq:pmap_to_z_depth}
\end{equation}

\noindent As mentioned in Section~\ref{sec:experiments} from the main paper, we report metrics in three different settings: ``Metric'', ``Scaled'' and ``Scaled+Shifted''. $\delta_1$ and AbsRel are evaluated in the three settings. Boundary Chamfer distance (CD) is reported in the ``Scaled+Shifted'' setting. In the following, $z_{\text{pred}}$ and $z_{\text{gt}}$ denote flattened $z$-depth vectors containing only valid pixels according to the ground-truth validity mask. We provide additional details about each setting.

\noindent \textbf{Metric Setting.} The ``Metric'' setting evaluates raw depth predictions without external metric alignment.

\noindent \textbf{Scaled Setting.} The ``Scaled'' setting evaluates predictions after applying the optimal scalar that minimizes the $\ell_2$ distance to the ground-truth $z$-depth:
\begin{equation}
    s^{\star}
    =
    \underset{s \in \mathbb{R}}{\arg\min}
    \left\|
        s z_{\text{pred}} - z_{\text{gt}}
    \right\|_2^2.
    \label{eq:optimal_scale}
\end{equation}
The resulting aligned prediction is
\begin{equation}
    z_{\text{pred}}^{\text{scaled}}
    =
    s^{\star} z_{\text{pred}}.
    \label{eq:scaled_z_depth}
\end{equation}
The optimal scale admits the closed-form solution
\begin{equation}
    s^{\star}
    =
    \frac{
        \left\langle
            z_{\text{gt}},
            z_{\text{pred}}
        \right\rangle
    }{
        \left\|
            z_{\text{pred}}
        \right\|_2^2
    }.
    \label{eq:optimal_scale_closed_form}
\end{equation}

\par\noindent\rule{\linewidth}{0.3pt}
\begin{proof}
Let
\begin{equation}
    F(s)
    =
    \left\|
        s z_{\text{pred}} - z_{\text{gt}}
    \right\|_2^2.
\end{equation}
Differentiating with respect to $s$ gives
\begin{equation}
    F'(s)
    =
    2s\left\|z_{\text{pred}}\right\|_2^2
    -
    2\left\langle
        z_{\text{gt}},
        z_{\text{pred}}
    \right\rangle.
\end{equation}
Setting $F'(s)=0$ yields \cref{eq:optimal_scale_closed_form}.
\end{proof}
\par\noindent\rule{\linewidth}{0.3pt}

\noindent \textbf{Scaled+Shifted Setting.} The ``Scaled+Shifted'' setting evaluates predictions after applying the optimal scale and shift that minimize the $\ell_2$ distance to the ground-truth $z$-depth:
\begin{equation}
    (s^{\star},t^{\star})
    =
    \underset{s,t \in \mathbb{R}}{\arg\min}
    \left\|
        s z_{\text{pred}} + t - z_{\text{gt}}
    \right\|_2^2.
    \label{eq:optimal_scale_shift}
\end{equation}
The resulting aligned prediction is
\begin{equation}
    z_{\text{pred}}^{\text{scaled+shifted}}
    =
    s^{\star} z_{\text{pred}} + t^{\star}.
    \label{eq:scale_shifted_z_depth}
\end{equation}
Let $\bar{z}$ denote the mean of $z$, and let $\tilde{z}=z-\bar{z}$ denote its centered version. The optimal scale and shift are
\begin{equation}
    s^{\star}
    =
    \frac{
        \left\langle
            \tilde{z}_{\text{gt}},
            \tilde{z}_{\text{pred}}
        \right\rangle
    }{
        \left\|
            \tilde{z}_{\text{pred}}
        \right\|_2^2
    },
    \qquad
    t^{\star}
    =
    \bar{z}_{\text{gt}}
    -
    s^{\star}\bar{z}_{\text{pred}}.
    \label{eq:optimal_scale_shift_closed_form}
\end{equation}

\par\noindent\rule{\linewidth}{0.3pt}
\begin{proof}
Let
\begin{equation}
    F(s,t)
    =
    \left\|
        s z_{\text{pred}} + t - z_{\text{gt}}
    \right\|_2^2.
\end{equation}
Differentiating with respect to $t$ gives
\begin{equation}
    \frac{\partial F}{\partial t}
    =
    2N
    \left(
        s\bar{z}_{\text{pred}}
        + t
        - \bar{z}_{\text{gt}}
    \right).
\end{equation}
Here, $N$ is the number of ground-truth valid pixels. Setting $\frac{\partial F}{\partial t}=0$ yields, for any fixed $s$,
\begin{equation}
    t(s)
    =
    \bar{z}_{\text{gt}}
    -
    s\bar{z}_{\text{pred}}.
    \label{eq:optimal_shift_given_scale}
\end{equation}
Since $F$ is convex in $(s,t)$, the joint minimization over $(s,t)$ reduces to minimizing $F(s,t(s))$ over $s$. Using the centered vectors defined above, we obtain
\begin{equation}
    F(s,t(s))
    =
    \left\|
        s\tilde{z}_{\text{pred}}
        -
        \tilde{z}_{\text{gt}}
    \right\|_2^2.
\end{equation}
We thus recover the scale-only problem, yielding the expression for $s^{\star}$ in \cref{eq:optimal_scale_shift_closed_form}. Substituting $s^{\star}$ into \cref{eq:optimal_shift_given_scale} yields the corresponding expression for $t^{\star}$.
\end{proof}
\par\noindent\rule{\linewidth}{0.3pt}

\noindent Depth-Anything-V2 is handled separately, as it predicts relative inverse $z$-depth. For this method, scale and scale-and-shift alignment are performed in inverse-depth space, after which the predictions are inverted to $z$-depth before computing the final metrics.

\noindent \textbf{Depth Metrics.} For a given prediction $z_{\text{pred}}$ and ground truth $z_{\text{gt}}$, $\delta_1$ is defined as
\begin{equation}
    \delta_1
    =
    \frac{1}{N}
    \sum_{i=1}^{N}
    \mathbf{1}
    \left[
        \max
        \left(
            \frac{z_{\text{pred},i}}{z_{\text{gt},i}},
            \frac{z_{\text{gt},i}}{z_{\text{pred},i}}
        \right)
        < 1.25
    \right],
    \label{eq:delta_1}
\end{equation}
where $N$ is the number of ground-truth valid pixels. Absolute Relative Error (AbsRel) is defined as
\begin{equation}
    \mathrm{AbsRel}
    =
    \frac{1}{N}
    \sum_{i=1}^{N}
    \frac{
        \left|
            z_{\text{pred},i}
            -
            z_{\text{gt},i}
        \right|
    }{
        z_{\text{gt},i}
    }.
    \label{eq:abs_rel}
\end{equation}
For the ``Metric'', ``Scaled'', and ``Scaled+Shifted'' settings, these metrics are computed using the raw, scaled, and scale-and-shift aligned predictions, respectively.

\noindent \textbf{Boundary Chamfer Distance.} The aligned $z$-depth prediction from the ``Scaled+Shifted'' setting is projected onto the planar camera rays to obtain the corresponding 3D point map:
\begin{equation}
    P_{\text{pred}}
    =
    z_{\text{pred}}^{\text{scaled+shifted}}
    \odot
    \frac{r}{r_z}.
    \label{eq:aligned_z_to_pmap}
\end{equation}
Let $B$ denote the set of evaluated ground-truth depth-boundary pixels, and let $\mathcal{P}_{B}$ and $\mathcal{P}_{B}^{\text{gt}}$ denote the predicted and ground-truth 3D points at these same pixels. Hence, $|\mathcal{P}_{B}|=|\mathcal{P}_{B}^{\text{gt}}|=|B|$. We define the predicted-to-target (P2T) and target-to-predicted (T2P) boundary distances as
\begin{equation}
    \mathrm{P2T}
    =
    \frac{1}{|B|}
    \sum_{p \in \mathcal{P}_{B}}
    \min_{q \in \mathcal{P}_{B}^{\text{gt}}}
    \|p-q\|_2.
    \label{eq:boundary_p2t}
\end{equation}
\begin{equation}
    \mathrm{T2P}
    =
    \frac{1}{|B|}
    \sum_{q \in \mathcal{P}_{B}^{\text{gt}}}
    \min_{p \in \mathcal{P}_{B}}
    \|q-p\|_2.
    \label{eq:boundary_t2p}
\end{equation}

The symmetric Boundary Chamfer Distance is then
\begin{equation}
    \mathrm{CD}
    =
    \frac{1}{2}
    \left(
        \mathrm{P2T}
        +
        \mathrm{T2P}
    \right).
    \label{eq:boundary_cd}
\end{equation}
The boundary set $B$ is obtained by applying Canny~\cite{canny} edge detection to the ground-truth $z$-depth after clamping depths to $[0.1,65]$\,m and linearly mapping the valid depth range to $[0,255]$. We use Canny thresholds of 100 and 200, no boundary dilation, and restrict evaluation to pixels whose $3\times3$ neighborhood is valid. Distances in \cref{eq:boundary_p2t,eq:boundary_t2p,eq:boundary_cd} are computed in 3D using the $\ell_2$ metric.

\noindent Following MDA and PPD, we compute the boundary Chamfer metrics on aligned predictions. We also evaluated these metrics without alignment, but found that they then become dominated by global metric-scale errors rather than boundary geometry: a point cloud that is globally closer to the ground truth can obtain better scores even when exhibiting worse flying-pixel artifacts or boundary quality. In that setting, the metrics therefore no longer provide a reliable measure of boundary alignment.

\subsection{Additional Details about Qualitative Visualizations}

\noindent \textbf{Optimal scale-and-shift alignment.} In the point cloud visualizations of \cref{fig:frontfig,fig:depth_and_pcd_views_suppl} from the main paper, we obtain point clouds by applying the optimal scale-and-shift alignment to each method's predicted $z$-depth and then projecting the aligned prediction along planar rays, as in \cref{eq:aligned_z_to_pmap}. Non-metric methods require such alignment before 3D projection, since an incorrect global scale and shift in $z$-depth distort the reconstructed point-cloud geometry, an effect we observed particularly clearly for PPD. For fairness, we therefore apply the same optimal metric alignment to all methods. An alternative protocol, more representative of a typical inference setting, would be to align each non-metric prediction to the output of a metric depth estimator such as MoGe2, while leaving metric predictions unchanged. However, this would make it more difficult to obtain consistent screen captures showing equivalent regions of the reconstructed point clouds because of residual metric variability across methods, and would also make it harder to maintain a consistent point size across methods for fair qualitative comparison. It would also not affect the main qualitative properties being illustrated here: flying-pixel behavior and surface smoothness.

\noindent \textbf{Visualization of predicted point map without optimal alignment.} In Figure~\ref{fig:ours_predictions_demo} from the main paper, panel (g), the point cloud predicted by OursStandalone is shown without optimal scale-and-shift alignment: the metric capability of our approach allows it to predict a meaningful, undistorted point cloud without requiring an external alignment module.

\noindent \textbf{No post-processing or point removal.} In all point cloud visualizations, we do not apply any point-removal or outlier-removal post-processing. We did not include post-processing methods that other methods mentioned could use in their implementation. Although statistical outlier-removal methods could suppress some flying pixels, we do not include them for several reasons: First, such procedures are not core components of the compared methods as presented in their respective papers.
Second, applying them to all methods for fairness would make it harder to isolate prediction errors attributable to the underlying methods themselves.
Third, applying such post-processing after reconstructing the point cloud from $z$-depth would make the qualitative visualizations inconsistent with the quantitative results reported in \cref{tab:quanti_boundary,tab:quanti_classical} in the main paper, which are computed directly from the $z$-depth predictions. Finally, the research problem considered here is not point removal, but accurate depth estimation at occlusion boundaries. Removing uncertain or erroneous points would therefore avoid the estimation problem rather than solve it. We further discuss the distinction between post-hoc flying-pixel suppression and accurate boundary estimation in Sec.~\ref{sec:removal_vs_accurate_boundary_estimation}.

\section{Additional Architecture Details}

\subsection{MLP Architecture}

Given a patch feature of dimension $D$, each head first projects it to a hidden dimension of $4D$, applies a GELU activation, and then projects it to the task-specific output dimension. Thus, each head has the form
\begin{equation}
    h(x) = W_2\,\mathrm{GELU}(W_1 x + b_1) + b_2,
\end{equation}
where $W_1$ maps from $D$ to $4D$ dimensions and $W_2$ maps from $4D$ to the corresponding output dimension.

\noindent All prediction heads are implemented as patch-wise MLPs using $1\times1$ convolutions. Since $1\times1$ convolutions do not mix information across patch tokens, they are equivalent here to applying the same MLP independently to each patch token.

\noindent This design is substantially simpler than a DPT-style decoder, which typically combines features from multiple backbone stages through projection, multi-scale fusion, and progressive upsampling. In contrast, each of our heads consists only of two point-wise linear projections separated by a GELU activation, without multi-scale fusion, spatial convolutions across patch tokens, or learned upsampling. As a result, the prediction heads add only a lightweight decoding stage on top of the backbone.

\subsection{Sigmoid Bounding}

We bound the predictions of the node depth head to $\left[m,M\right]$ using a sigmoid transformation (\cref{eq:sigmoid_bounding}).
\begin{equation}
\label{eq:sigmoid_bounding}
    e \leftarrow m + (M-m)\sigma(e)
\end{equation}
where $e$ denotes the unconstrained node Euclidean-depth prediction and $\sigma$ is the sigmoid function.

\subsection{Graph Interpolation}

\noindent \textbf{Graph Interpolation.} In some rare cases, we observed that discontinuity errors can lead to disproportionate edges in the graph. To avoid this, we remove graph connections whose 3D extent is disproportionate to their local neighborhood. For each candidate connection, we compare its 3D length with the lengths of neighboring connections and reject it when it is at least six times larger than the smallest non-negligible neighboring edge or when its length exceeds $1$\,m. This prevents geometrically implausible connections from propagating depth information during interpolation. We then interpolate the dense Euclidean-depth prediction from the retained graph connections and the predicted depth anchors.

\noindent \textbf{Boundary-Aware Smoothing.} Due to the patch-based nature of the graph, the set of depth nodes connected to a pixel can change abruptly when crossing a patch boundary. As a result, graph interpolation produces smooth predictions within each patch but may introduce small discontinuities between neighboring patches. We therefore apply iterative boundary-aware smoothing to remove these patch-boundary artifacts. The smoothing explicitly respects the predicted graph boundaries. Pixel pairs belonging to the same connected instance are allowed to exchange depth information, whereas smoothing is strictly prevented across predicted discontinuities. In addition, the smoothing strength is progressively reduced in the vicinity of these discontinuities. This produces strong smoothing within continuous surfaces while preserving sharp depth boundaries, instead of averaging foreground and background depths across discontinuities and thereby introducing flying pixels.

\subsection{Mesh Prediction}

When mesh extraction is enabled, MonoManiac extracts a triangular mesh directly from the predicted point map by treating each pixel as a potential mesh vertex. For each $2\times2$ pixel cell, we add each of its two possible triangles only when the corresponding horizontal and vertical pixel connections are valid according to the predicted within-patch instances and inter-patch graph connectivity. Finally, we simplify the resulting mesh using the \texttt{fast\_simplification} library with a target reduction of $95\%$. The predicted structural graph could potentially support the extraction of more structured mesh topologies. Here, however, we use this simple procedure only to demonstrate that a surface mesh can be extracted directly from MonoManiac's predictions.

\section{Additional Training Details}
\label{sec:suppl_training_details}

\subsection{Hyperparameters and Pre-Trained Weights}

In the MonoManiac network, we set $m=0.1$\,m and $M=25$\,m, which can be interpreted as the validity range of our depth pseudo-sensor. We set $M=25$\,m to cover the typical distances encountered in most indoor environments. We initialize the ViT backbone from the pretrained DINOv3~\cite{dinov3} ViT-H+/16 checkpoint released by the DINOv3 authors. Since its patch size is $16$, we set $P=16$ accordingly. We set the feature dimension to the backbone embedding dimension, $D=1280$. We use an internal resolution $(H_n,W_n)=(768,1024)$. We set the base learning rate to $3\times10^{-4}$, the weight decay to $10^{-2}$, and use $100$ warmup steps. Gradient accumulation yields an effective batch size of $128$.

\subsection{Training Dataset Processing}
\subsubsection{Training Data Curation}
\label{sec:data_curation}

\noindent \textbf{Enforcing Consistent Conventions.} A depth estimator should ideally follow a consistent convention regarding which physical surfaces are assigned depth. Ambiguities arise for materials and scene elements such as water, sky, and transparent objects. For example, for a transparent window, the target depth may correspond either to the glass surface itself or to the objects visible behind it. For supervised training, the important point is that this convention remains consistent across samples. In our setting, we aim to predict the depth of the physical surface. In particular, transparent windows should be represented by 3D points located on the glass surface rather than on objects visible behind it. More generally, we associate depth with material surfaces, including liquid surfaces. In HyperSim, water is represented geometrically in the same way as solid surfaces and therefore does not introduce a particular ambiguity. Sky regions are represented by distant geometry and are consequently treated as distant surfaces. Transparent objects require additional care because their annotations are not fully consistent in HyperSim~\cite{hypersim}, our training dataset. In some scenes, the depth map represents the glass surface, whereas in others no geometry is assigned to the transparent surface and the depth instead corresponds to objects behind it. Since our chosen convention is to predict the transparent surface itself, we manually exclude scenes following the latter convention.

\noindent \textbf{Erroneous Sample Removal.} We observed erroneous depth annotations for some small glass objects, particularly bottles, household liquid containers, and glass lamps, and therefore exclude the affected samples. We additionally remove samples for which we identify erroneous camera rays or missing data. For reproducibility, the complete list of retained training samples is provided with our released code.

\subsubsection{Automatic Geometric Annotations}
\label{sec:geometric_annotations}

To obtain the geometric labels required for training (node activation, node depths, connectivity, and pixel instances), we extract patch-level geometric instances from each target point map using the following procedure:

\noindent \textbf{Step 1:} We construct a 3D graph by connecting each point in the target point map to its immediate horizontal and vertical pixel neighbors. We then remove edges that are unlikely to correspond to surface continuity. An edge is classified as a discontinuity if its 3D length exceeds $0.3$\,m or if it is disproportionate, by a factor of at least $6.0$, relative to at least one neighboring edge of the same orientation.

\noindent \textbf{Step 2:} We separate inter-patch and intra-patch edges and compute connected components using only the intra-patch graph, requiring at least two nodes per component. In the rare case where at least one patch contains no valid component, we discard the sample.

\noindent \textbf{Step 3:} For each patch, we retain at most $K$ components and order them by the Euclidean depth of the 3D point associated with the 2D median of each component. These depths define the node-depth annotations. The number of geometric instances is annotated as the number of retained components in the patch. The pixel-instance assignment is defined by assigning each pixel the local index of its component in this ordered list. For each patch instance, vertical connectivity is annotated as positive if the instance contains a pixel on the bottom row of the patch that is connected, through an inter-patch edge, to the patch below. Horizontal connectivity is annotated analogously for pixels on the rightmost patch column connected to the neighboring patch on the right.

\noindent We use $K=3$, since patches containing more than three geometric instances are extremely rare in our training dataset. A larger value may be beneficial in more geometrically complex environments, such as forests, where many distinct surfaces can occur within the 2D neighborhood of leaves and branches. However, this would also require training data with sufficiently precise geometric annotations in such environments.

\subsection{Training Attempts}

\noindent \textbf{Frozen vs. Learnable Backbone.} We initially attempted to train only the MLP prediction heads while keeping the pretrained DINOv3~\cite{dinov3} backbone frozen. This yielded reasonable results for the depth-regression task, consistent with the DINOv3 authors' explicit report that frozen DINOv3 features support strong depth prediction performance with a lightweight probe~\cite{dinov3}. However, performance was unsatisfactory for the classification tasks, namely node activation, connectivity, and pixel-instance assignment. We observed substantial improvements after unfreezing the ViT backbone. We therefore make all modules learnable and train the complete network jointly in a single stage.

\noindent \textbf{Shared vs. Separate Backbones.} Since the raw prediction of each head does not directly depend on the outputs of the other heads, the heads could in principle be trained independently. However, in our architecture they share the same learnable ViT backbone and therefore rely on a common feature representation. We considered the possibility that joint training could cause the shared features to specialize excessively toward some tasks at the expense of others. To investigate this, we trained a separate DINOv3 ViT-S/16+ backbone and prediction head for each task, such that every backbone--head--loss pathway was fully independent. We compared this configuration against a MonoManiac variant using a single shared ViT-L backbone, choosing these configurations because they resulted in approximately comparable computational requirements in terms of VRAM usage and training speed. The shared-backbone configuration performed better than the separate-backbone configuration. Interestingly, this was also true when considering the individual prediction heads: each task performed better when using features from the larger shared backbone than when using its own smaller dedicated backbone. This result admits at least two possible explanations. First, the benefit of the larger backbone may outweigh any negative interaction caused by sharing features across tasks. Second, joint training may provide beneficial transfer between tasks, with the different supervision signals encouraging the backbone to learn a stronger shared representation. Our experiment does not isolate these two effects, since the shared and separate configurations use backbones of different sizes. Establishing their respective contributions would require a controlled comparison at matched backbone capacity. In practice, using a separate ViT for every prediction head would also substantially increase the total model and training cost. Given both this computational disadvantage and the better empirical performance of the shared-backbone configuration, we retain a single shared ViT backbone for all prediction heads.

\noindent \textbf{Scaling from ViT-L to ViT-H+.} We initially trained MonoManiac with a ViT-L backbone, which already yielded state-of-the-art performance, but observed substantial improvements on the classification tasks when scaling to ViT-H+. We therefore use ViT-H+ in our final model. Despite using a larger ViT-H+ backbone rather than the ViT-L backbones used by most other methods in our benchmark, MonoManiac remains comparable in total parameter count to PPD, MDA, and DepthPro, as shown in Tab.~\ref{tab:benchmark_methods}. Its inference time is also comparable to MDA and PPD, while requiring substantially less VRAM for metric 3D prediction, as shown in Tab.~\ref{tab:quanti_inf_cost}. Maintaining comparable parameter count, inference time, and VRAM usage despite the larger backbone is enabled in part by MonoManiac's lightweight prediction heads described above. In contrast, DepthPro, DAV3, and the DA3-based MDA variant use DPT-style decoding with multi-scale feature reassembly and fusion. PPD additionally performs feature fusion across multiple loaded models and uses a smaller patch size, resulting in a substantially larger number of image tokens at comparable input resolutions.

\noindent \textbf{Attempt with a Pre-Trained Depth Model.} A natural alternative is to replace the generic pretrained DINOv3 backbone with a backbone already pretrained for depth estimation, such as DAV3. This would also provide an informative comparison with MDA, which likewise fine-tunes a DAV3 model. To investigate this direction, we reprocessed our training data to generate geometric annotations compatible with DAV3's patch size of $14$, instead of the patch size of $16$ used by DINOv3, and attempted to train MonoManiac using DAV3. In our initial experiments over a few epochs, however, training did not converge satisfactorily: the losses remained substantially higher than in our DINOv3-based training. We suspect that DAV3 requires a different optimization configuration or hyperparameter tuning, but our current experiments are insufficient to determine the cause. Further investigation of depth-pretrained backbones therefore represents a promising direction for future work.

\noindent \textbf{Dense Regression Baseline with the Same Backbone and Training Data.} We also trained a conventional dense depth-regression baseline using a DINOv3 ViT-L backbone with a ConvNeXt decoder on the same training dataset. Despite yielding reasonable depth predictions overall, this model exhibited systematic flying-pixel artifacts at occlusion boundaries. Since the training depth maps themselves do not contain such flying-pixel artifacts, this experiment shows that systematic flying pixels can persist even when training on our high-quality, carefully curated, flying-pixel-free dataset with a strong pretrained backbone. This indicates that the artifacts arise from the prediction formulation itself rather than simply from deficiencies in the training data. It also corroborates the observation made in Sec.~\ref{sec:intro} of the main paper that flying-pixel artifacts appear to be inherent to pixelwise regression and persist despite increased data or compute.
{
    \small
    \bibliographystyle{ieeenat_fullname}
    \bibliography{main}
}


\end{document}